\documentclass[lettersize,journal]{IEEEtran}
\usepackage{amsmath,amsfonts}
\usepackage{algorithmic}
\usepackage{algorithm}
\usepackage{array}
\usepackage[caption=false,font=normalsize,labelfont=sf,textfont=sf]{subfig}
\usepackage{textcomp}
\usepackage{stfloats}
\usepackage{url}
\usepackage{verbatim}
\usepackage{graphicx}
\usepackage{cite}

\usepackage{amssymb}
\usepackage{booktabs}
\usepackage{colortbl}
\usepackage[table]{xcolor}
\usepackage{makecell}
\usepackage{multirow}
\usepackage{bbding}
\usepackage{pifont}
\newcommand{\rev}[1]{\textcolor{black}{#1}}
\newcommand{\rerev}[1]{\textcolor{black}{#1}}

\begin{document}

\title{\rev{2D Gaussian Splatting for Semantic Segmentation via Discrete-to-Continuous Representation toward Boundary-Preserving Feature Upsampling}}



\author{
    Gaocheng Zhang,
    Qi Li,
    Longxi Zheng,
    Junjie Huang,
    Jiaxin Cai,
    Xingsi Xue,
    Wenxi Liu,
    Chunhua Shen
}



\maketitle

\begin{abstract}
High-quality semantic segmentation requires not only rich semantic understanding but also precise delineation of object boundaries. 
\rev{While prevailing methods rely on discrete feature representations that often lead to boundary misalignment, jagged contours, and blurry edges along complex contours,}
we present GSSeg, a novel semantic segmentation paradigm based on Gaussian Splatting that has been successfully applied to 3D scene reconstruction. Specifically, GSSeg reformulates the discrete feature space as continuous Gaussian fields, thereby rendering spatial continuity modeling to produce high-quality segmentation results. However, directly adapting 2DGS to existing pipelines suffers from the structural granularity loss in low-resolution features and the inherent low-pass limitations of Gaussian rendering. 
\rev{To address the insufficient structural granularity available for discrete-to-continuous transformation, }
we propose the cross-layer neighborhood interaction scheme utilizing alternating global scanning, which establishes cross-scale contextual cues to enhance adaptive Gaussian kernel generation. Additionally, addressing the inherent low-pass limitations of Gaussian rendering, we introduce spatial uncertainty-aware resampling driven by resolution bias estimation, 
\rev{which selectively compensates for high-frequency details attenuated during Gaussian rendering.}
Furthermore, we introduce an effective Gaussian kernel initialization strategy that approximates Gaussian radial basis function interpolation, ensuring model training stability.
Comprehensive experiments on standard benchmarks, especially high-resolution matting-level dataset MaSS13K, demonstrate that GSSeg achieves state-of-the-art performance.
The source code will be released at \url{https://github.com/chichengfengxue/GSSeg}.
\end{abstract}


\begin{figure}[t]
    \centering
    \includegraphics[width=1.0\linewidth]{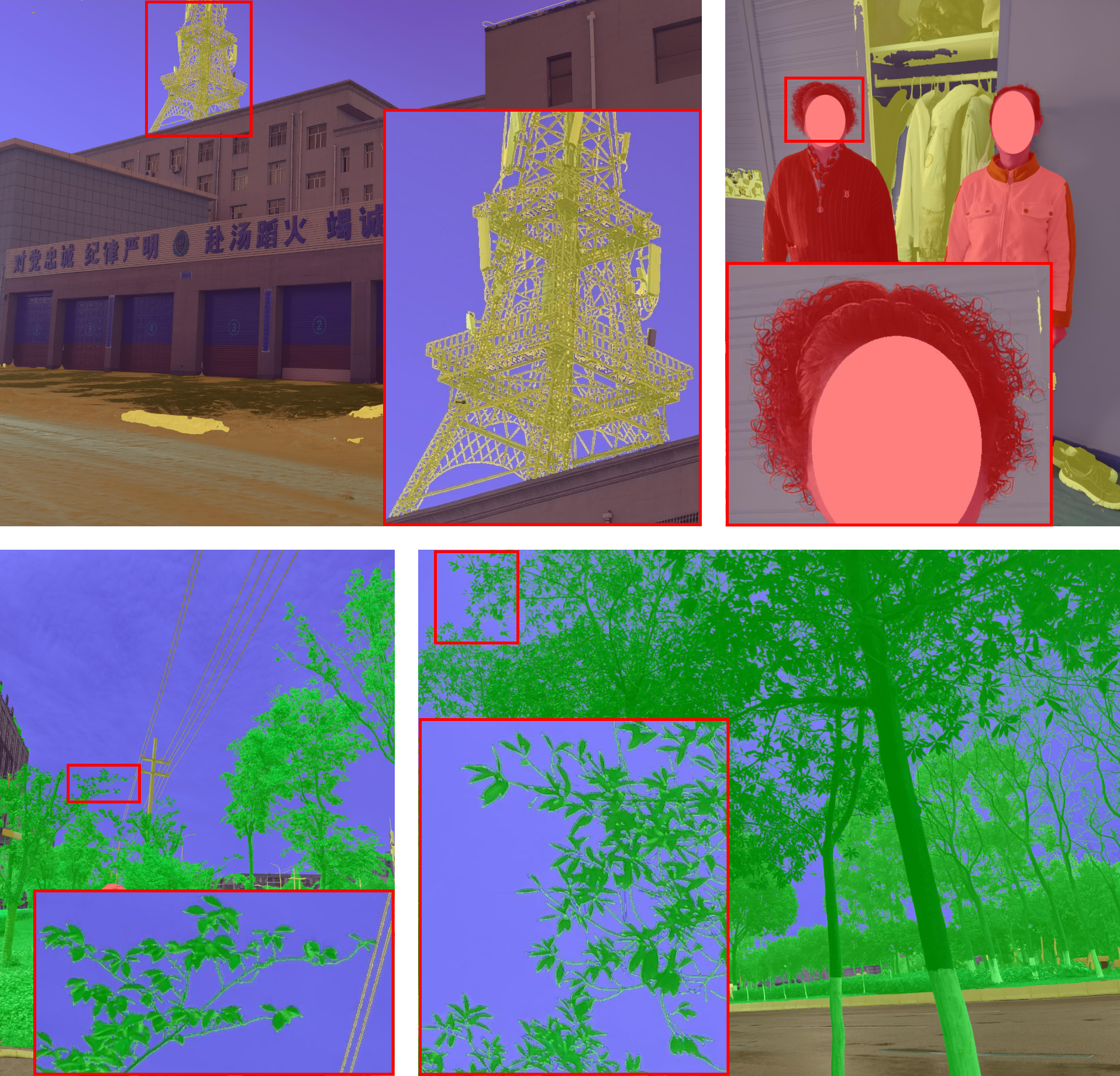}
    \caption{Visualization of the segmentation results on some challenging cases from the high-resolution matting-level semantic segmentation dataset MaSS13K~\cite{xie2025mass13k}. The proposed approach, GSSeg, can precisely extract complex object boundaries with correct semantic understanding via 2DGS-based feature representation. Please zoom-in for a better view.
    }
    \label{fig:teaser}
\end{figure}

\section{Introduction}\label{sec:intro}

\begin{figure}[t]
    \centering
    \includegraphics[width=1.0\linewidth]{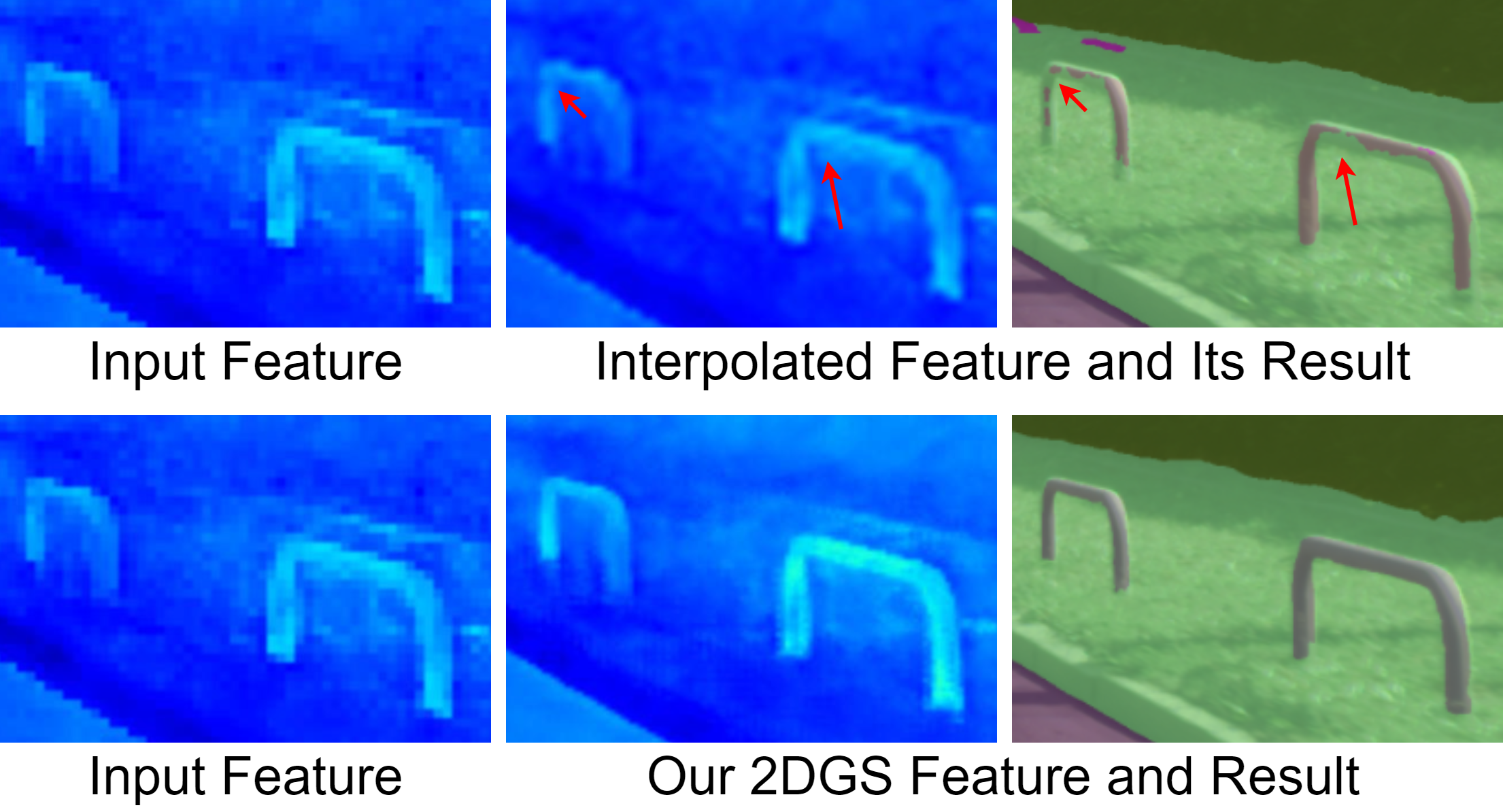}
    \caption{
    {Visual comparison of interpolated and our 2DGS features. \textbf{Top:} Bilinear interpolation causes boundary shifts and jagged artifacts. \textbf{Bottom:} 2DGS feature adaptively represents boundaries to yield precise segmentation results.}
    }
    \label{fig:edge}
\end{figure}

\IEEEPARstart{S}{emantic}  segmentation is one of the most fundamental and challenging tasks in computer vision, which aims at classifying each pixel in the image into a semantic category. High-quality semantic segmentation fundamentally relies on two critical capabilities: modeling rich semantic contexts and capturing precise spatial boundaries. 
Recent approaches \cite{badrinarayanan2017segnet,xie2021segformer,guo2022segnext} typically employ multi-scale feature fusion architectures with progressive downsampling. These methods commonly combine high-level semantic features from deeper layers with high-resolution features from shallower layers via interpolation techniques (e.g., nearest-neighbor or bilinear). Unfortunately, as shown in Fig.~\ref{fig:edge}, standard interpolation relies on fixed, content-agnostic operators that lack the adaptability to adjust based on feature content, often resulting in boundary misalignment.
To address this issue, existing methods \cite{wang2021carafe++,lu2022fade,lu2022sapa} dynamically reassemble features within predefined neighborhoods using adaptive upsampling kernels.
\rev{However, these approaches essentially manipulate discrete feature representations through operations like offsetting or reassembling, which inherently introduces boundary shifts, jagged contours, and blurry semantic transitions\cite{song2025continuous,wei2024medsam}. }
Moreover, fixed geometric constraints, such as predetermined kernel sizes, limit the model's ability to accurately represent objects with intricate contours\cite{wang2021carafe++,wang2025adaptive}. Consequently, current paradigms still face persistent difficulty in achieving precise boundary delineation.

Recent advances in Gaussian Splatting have established it as a powerful technique for detailed scene rendering and 3D reconstruction (e.g.,~\cite{huang20242d,kerbl20233d}). This paradigm models spatial structures with a sparse set of anisotropic Gaussians, generating complex details through the blending of these distributions and enabling efficient, high-fidelity reconstruction. This approach has been effectively extended to the 2D image domain~\cite{peng2025pixel,zhang2024gaussianimage,wugausam}, where several studies have represented images or segmentation masks via continuous 2D Gaussian fields, demonstrating efficacy in precise boundary reconstruction.
In this paper, we adapt 2D Gaussian Splatting (2DGS) to semantic segmentation, proposing a novel paradigm named \textit{GSSeg}. 
\rerev{Our framework leverages continuous Gaussian field as an intermediate representation to improve boundary delineation and fine-structure preservation during feature upsampling.}
\rev{
Specifically, GSSeg employs a learnable bank of Gaussian kernels, which are adaptively selected and combined based on discrete features from a backbone encoder. 
This process constructs a continuous Gaussian feature field, which is subsequently rendered onto the finite target grid required by the downstream decoder to generate the final segmentation map, thereby improving segmentation accuracy, particularly for object boundaries.}

However, directly adapting 2DGS to existing segmentation pipelines faces two major issues.
First, standard downsampling operations inevitably induce irreversible loss of high-frequency spatial details ~\cite{chen2024frequency}. The resulting compressed backbone features therefore lack the fine-grained structural fidelity required for a continuous semantic field. Critically, while integrating 2DGS facilitates a discrete-to-continuous conversion, it cannot recover information already lost during this compression.
On the other hand, reconstructing these missing details typically benefits from broader contextual cues. Yet, since Gaussian primitives have theoretically unbounded spatial influence and semantic boundaries form continuous structures, operations confined to local neighborhoods risk producing inconsistent field representations. Consequently, an effective framework must not only restore lost granular details but also harmonize them within a globally coherent context.
To address this, we propose a Cross-Layer Alternating Global Scanning (CLAGS) module that employs State Space Models (SSMs) ~\cite{gu2021efficiently,gu2021combining,smith2022simplified} to perform multi-scale feature integration prior to Gaussian field generation. 
This module formulates cross-scale feature interaction within corresponding spatial neighborhoods as a causal sequence modeling task. 
CLAGS thereby establishes the global dependencies necessary to recover lost granular details and coordinates the unbounded influence of individual Gaussian kernels, ensuring the continuity of semantic boundaries. This mechanism enables subsequent adaptive Gaussian generation to synthesize fine-grained local details within a globally coherent structural context.


\begin{figure}[t]
    \centering
    \includegraphics[width=1.0\linewidth]{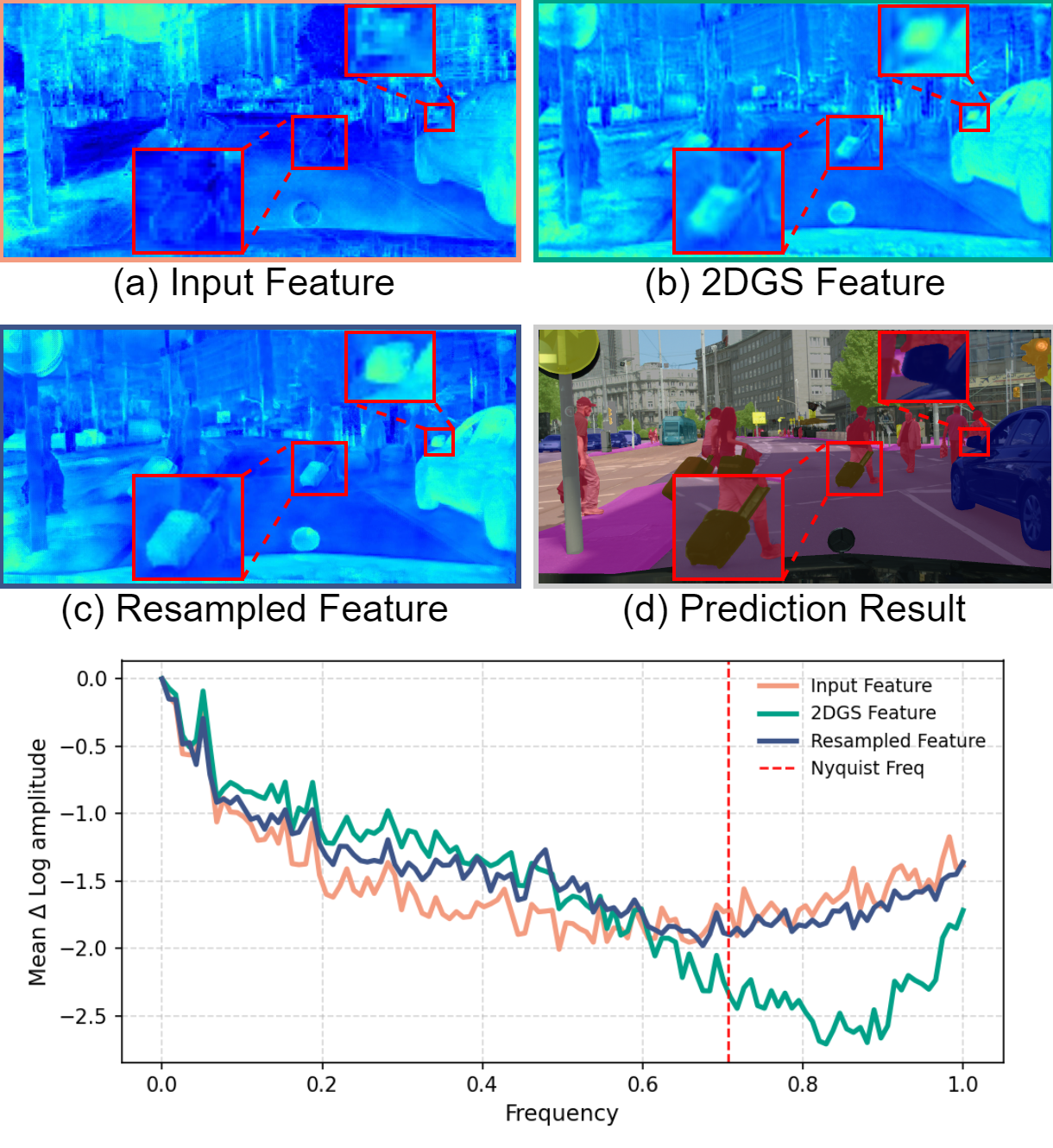}
    \caption{
    \textbf{Top:} Visualization of an exemplar input feature alongside its corresponding 2DGS feature and subsequent resampled feature. The 2DGS feature (b) notably accentuates small and distant objects, though with residual blurring. The resampling operator (c) effectively addresses this, enhancing feature sharpness and delineation.
    \textbf{Bottom:} Fourier spectral analysis showing the mean change in log amplitude across frequencies for the input feature, 2DGS feature, and resampled feature, respectively. The spectral plot quantitatively confirms the inherent high-frequency attenuation of 2DGS and the amplitude gain from resampling, which is coherent to the figures on the top visually.
    }
    \label{fig:visfreq}
\end{figure}

Second, while 2DGS offers geometric flexibility through adaptive kernel scaling and rotation, the inherent low-pass characteristic of the Gaussian function attenuates high-frequency signals, limiting its capacity to represent sharp boundaries and fine details. To mitigate this limitation, we introduce a spatial uncertainty-aware resampling mechanism, driven by a Resolution Bias Estimation (RBE) module. This module quantifies the local sensitivity of the feature field to resolution reduction, explicitly identifying spatial regions where high-frequency information is most vulnerable to loss. The estimated bias map then guides an offset estimator to concentrate its refinement on these high-uncertainty areas, enabling the targeted recovery of attenuated high-frequency components. As illustrated in Fig.~\ref{fig:visfreq}, this process effectively sharpens boundaries and enhances fine details, improving the overall representational fidelity of the Gaussian field.

Furthermore, the joint optimization of multiple Gaussian fields presents significant practical challenges, characterized by high computational complexity and acute sensitivity to initialization. This often leads to unstable training or convergence failure. The primary source of instability is the vast, high-dimensional solution space coupled with the broad spatial influence of each Gaussian kernel, which readily traps optimization in poor local minima~\cite{peng2025pixel}. To mitigate this, we introduce a simple yet effective Gaussian kernel initialization strategy inspired by Gaussian radial basis function (RBF) interpolation~\cite{rashidinia2016stable}. Emulating the stability of standard RBF interpolation, which utilizes uniformly distributed isotropic basis functions, we initialize all kernels with identical, isotropic parameters. This yields a well-conditioned, spatially uniform starting configuration, providing a stable foundation from which the model can then adapt to capture complex local geometries during training.

In comprehensive experiments, we demonstrate that GSSeg achieves the state-of-the-art performance across multiple mainstream datasets including Cityscapes~\cite{cordts2016cityscapes}, ADE20K~\cite{zhou2017scene}, COCO-Stuff~\cite{caesar2018coco} as well as the high-resolution matting-level dataset MaSS13K~\cite{xie2025mass13k}, as it enables more precise representation of boundary details, 
\rev{effectively alleviating artifacts such as jagged edges and boundary misalignment (see Fig.~\ref{fig:teaser}).}

\rev{Particularly, GSSeg can be integrated into diverse encoder-decoder segmentation architectures, and consistently improves their performance across multiple benchmarks (as shown in Fig.~\ref{fig:radar}).}



Our main contributions are summarized as follows:
\begin{itemize}
\item We propose GSSeg, a novel 2DGS-based semantic segmentation framework that transforms discrete features into continuous Gaussian fields, enabling complex structure and boundary modeling towards high-quality segmentation.

\item To strengthen the incomplete granularity information within GSSeg, we propose a cross-layer neighborhood interaction scheme utilizing alternating global scanning via SSMs for adaptive Gaussian kernel generation.
\item To overcome the inherent low-pass limitations of Gaussian rendering, we introduce spatial uncertainty-aware resampling driven by resolution bias estimation, explicitly localizing high-frequency regions to effectively recover high-frequency components.

\item We propose an effective Gaussian kernel initialization strategy by approximating Gaussian radial basis function interpolation, establishing a well-conditioned prior to ensure training stability.
\rev{\item We demonstrate that GSSeg achieves high-quality semantic segmentation across multiple benchmarks, with particular advantages in boundary delineation and fine-structure preservation, especially on the high-resolution matting-level dataset MaSS13K. Furthermore, when integrated with existing segmentation architectures, GSSeg consistently improves their performance.}
\end{itemize}

{In the following sections, we first review the related work concerning 2D Gaussian Splatting and feature representation learning in Section~\ref{sec:related}. Section~\ref{sec:method} elaborates on the proposed GSSeg framework, detailing the theoretical formulation of the discrete-to-continuous transformation, the Gaussian kernel initialization strategy, the cross-layer alternating global scanning scheme, and the spatial uncertainty-aware resampling mechanism. Section~\ref{sec:Experiments} presents comprehensive experimental results, including comparisons with state-of-the-art methods, experiments on high-resolution matting-level benchmarks, ablation studies, and effectiveness analyses. Finally, Section~\ref{sec:conclusion} concludes the paper.}

\section{Related Work}
\label{sec:related}

In this section, we survey the recent progress on 2DGS for vision tasks. Additionally, we investigate the related works on kernel-based and sampling-based feature representation.


\subsection{2D Gaussian Splatting for Vision Tasks}
Gaussian splatting has opened new avenues across multiple disciplines. Beyond classical applications such as SLAM, dynamic-scene modeling, AIGC, and autonomous driving, 2DGS is now increasingly exploited for 2D image tasks. \cite{zhang2024gaussianimage} first leveraged GS for 2D image representation, exploiting its massively-parallel pipeline and real-time rasterization to outperform INR-based methods in both training efficiency and decoding throughput. \cite{hu2025gaussiansr} extended GS to arbitrary-scale super-resolution, achieving superior quality with reduced parameter count. 
\cite{zhang2024image} proposed an anisotropic, color-aware 2D Gaussian representation that is flexible, compact, and content-adaptive.
\cite{peng2025pixel} introduced adaptive positional drift into 2DGS, enabling dynamic location learning in Gaussian space. 
While 2DGS has been applied to image representation~\cite{zhang2024gaussianimage}, super-resolution~\cite{zhang2024image,hu2025gaussiansr,peng2025pixel}, and medical imaging~\cite{wugausam}, our work extends its utility by exploring its potential for general semantic segmentation.
For image segmentation, GauSAM~\cite{wugausam} integrates 2DGS with the Segment Anything Model (SAM)~\cite{kirillov2023segment} for medical images, treating masks as continuous Gaussian probability fields to ensure spatial continuity and boundary precision. However, it employs a single Gaussian field to represent masks of all semantic classes, 
{where the Gaussian primitives tend to be dominated by large and simple categories, which limits its ability to accurately capture fine boundaries of small objects~\cite{wugausam}. 
In contrast, our method leverages the strengths of 2DGS to model intermediate image features, thereby achieving superior multi-class semantic segmentation performance while precisely and continuously modeling boundary structures. }

\subsection{Kernel-based Feature Representation}
Traditional kernel-based feature representations, exemplified by nearest neighbor and bilinear interpolation, rely on fixed or manually crafted kernels determined solely by pixel-wise distance. Although subsequent approaches like deconvolution~\cite{zeiler2014visualizing}, Pixel Shuffle~\cite{shi2016real}, and DUpsampling~\cite{tian2019decoders} introduce learnable parameters to refine the representation, they remain constrained by static kernels and fixed receptive fields.
In recent years, there has been growing interest in dynamic properties. As a manually defined operator, unpooling~\cite{badrinarayanan2017segnet} exhibits dynamic behavior by determining upsampling positions based on max-pooling indices. CARAFE~\cite{wang2021carafe++} introduces a lightweight, content-aware upsampling operator that dynamically reconstructs local decoder features in a context-aware manner. Similarly, A2U~\cite{dai2021learning} and IndexNet~\cite{lu2020index} leverage encoder features for dynamic upsampling. SAPA~\cite{lu2022sapa} and FADE~\cite{lu2022fade} extend this approach by incorporating both encoder and decoder features to generate upsampling kernels. 
\rev{FreqFusion~\cite{chen2024frequency} further performs frequency-aware feature fusion by predicting adaptive low-pass and high-pass filters and reassembling discrete multi-resolution features. A more detailed comparison between GSSeg and FreqFusion in terms of their overall pipelines and core mechanisms is provided in the supplementary material.}
The key characteristic of these methods lies in the use of data-dependent upsampling kernels, whose parameters are predicted by subnetworks. 
Despite their effectiveness, these dynamic kernel-based methods require fixed kernel sizes and shapes (e.g., a $5 \times 5$ square), which significantly restricts their capacity to model diverse upsampling patterns. 
{However, leveraging the geometric flexibility of Gaussian primitives,} our approach circumvents the inherent limitations of fixed kernel sizes and shapes by avoiding the need to directly learn such kernels.

\subsection{Sampling-based Feature Representation}
In recent years, with the aim of enhancing feature fusion, numerous approaches have been put forward to align low-resolution and high-resolution features by means of adjusting sampling coordinates. SFNet~\cite{li2024sfnet}, AlignSeg~\cite{huang2021alignseg}, and FaPN~\cite{huang2021fapn} leverage deformable convolutions~\cite{dai2017deformable} or predicted offsets to align features hierarchically. IFA~\cite{hu2022learning} aligns multi-resolution features with implicit offsets by employing implicit neural representations. Dysample~\cite{liu2023learning} learns upsampling through learning to dynamically sample coarse high-level features. Furthermore, certain studies \cite{zhang2018exfuse,yu2018learning,takikawa2019gated} utilize channel attention or gating mechanisms to combine low-level and high-level features, adopting adaptive weights conditioned on high-level features. 
\rev{In contrast to the aforementioned methods that prioritize spatial alignment, our approach rethinks the sampling mechanism from the perspective of high-frequency structure recovery within an overall Gaussian feature representation framework. Instead of using adaptive sampling to reconstruct higher-resolution feature maps, as in Dysample~\cite{liu2023learning}, the proposed resampling module refines the rendered Gaussian feature by compensating for high-frequency details that may be attenuated during Gaussian rendering. Accordingly, we introduce resolution bias estimation to enable spatial uncertainty-aware resampling, explicitly retrieving high-frequency information. Meanwhile, unlike IFA~\cite{hu2022learning}, which models cross-resolution alignment through implicit coordinate-based feature querying, GSSeg explicitly constructs Gaussian primitives for continuous feature representation. Both ultimately produce finite-grid features for standard segmentation decoders.} 
\rev{Further conceptual and implementation comparisons with Dysample and IFA are provided in the supplementary material.}

\begin{figure*}[t]
    \centering
    \includegraphics[width=1\linewidth]{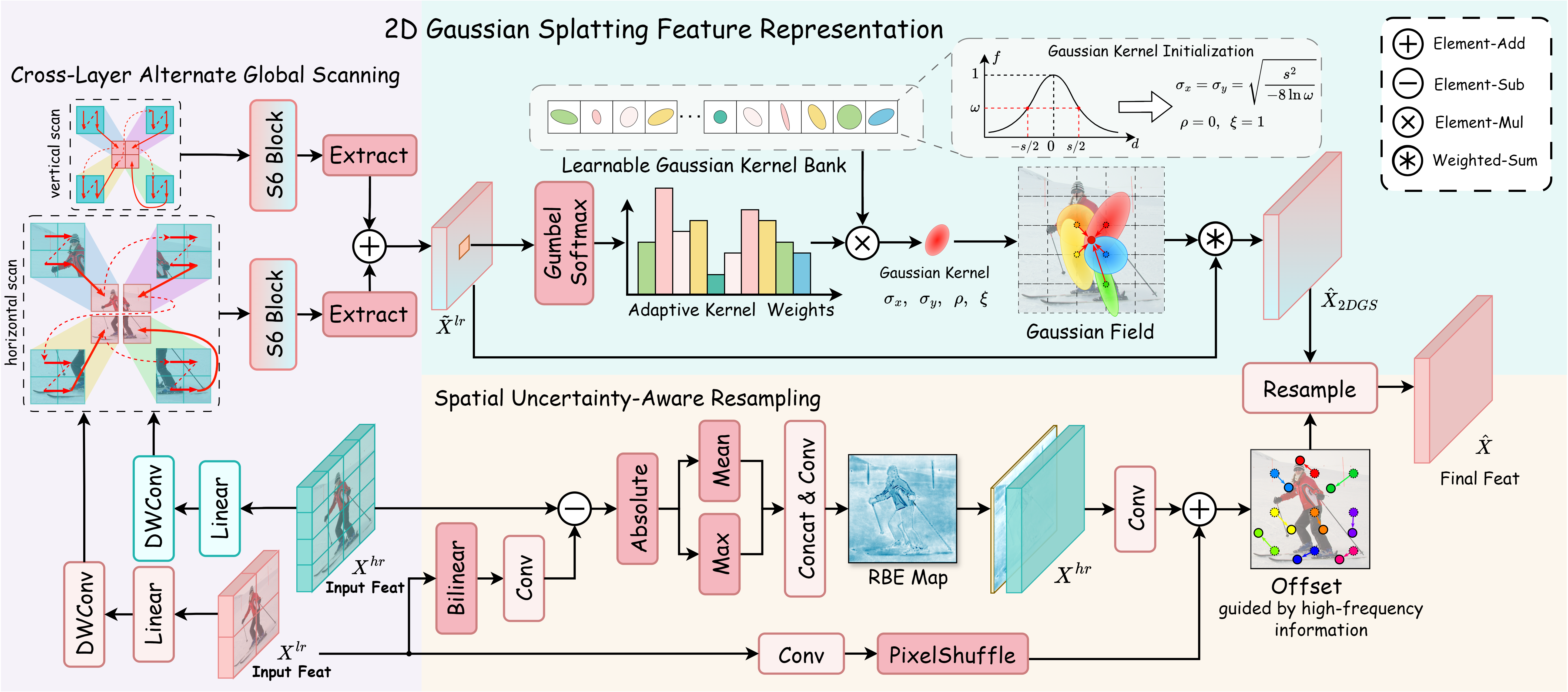}
    \caption{Illustration of our proposed 2DGS Feature Representation method. 
    Deep ($X^{lr}$) and shallow ($X^{hr}$) features from the backbone are organized via cross-layer alternating global scanning, followed by S6 blocks~\cite{gu2024mamba} to facilitate cross-scale neighborhood interaction and yield globally and inter-scale enhanced representations $\tilde{X}^{lr}$.
    This enhanced representation then guides the selection and combination of kernels from a learnable Gaussian kernel bank to construct a continuous Gaussian field, from which $\hat{X}_{2DGS}$ is obtained via sampling. Subsequently, the resolution bias estimation (RBE) map drives spatial uncertainty-aware resampling, applying learnable coordinate offsets to explicitly recover high-frequency information for the final output $\hat{X}$.
    Red and cyan blocks denote deep and shallow feature streams, respectively.
    }
    \label{fig:framework}
\end{figure*}

\section{Our Proposed Method}
\label{sec:method}
\subsection{Preliminaries}

Following the formulation of \cite{zhang2024gaussianimage}, an image can be rendered from a collection of primitives, each modeled as a 2D Gaussian kernel $G$. Each kernel $G$ is parameterized by its center $\mu$ ($\mu \in \mathbb{R}^{2}$), the $2 \times 2$ covariance matrix $\boldsymbol{\Sigma}$, the opacity $\xi$ ($\xi \in \mathbb{R}$), and a set of color coefficients $\mathbf{c}$. Formally, a primitive can be represented as $G=(\mu,\xi,\boldsymbol{\Sigma}, \mathbf{c})$, and the corresponding Gaussian field can be defined as:
\begin{equation}
\label{eq:gaussian}
f(p|\mu,\xi,\boldsymbol{\Sigma})\sim \xi \cdot e^{-\frac{1}{2}(p-\mu)^\mathsf{T}\boldsymbol{{\Sigma}}^{-1}(p-\mu)},
\end{equation}
where $p$ refers to an arbitrary image coordinate in the $\mathbb{R}^{2}$ space. 
The color at the position $p$ is obtained by aggregating the contributions from all the Gaussian kernels:
\begin{align}
\label{eq:gs}
\mathcal{C}(p)=\sum_{i=1}^N\mathbf{c_i}\cdot f(p|\mu_i,\xi_i,\boldsymbol{\Sigma_i}),
\end{align}
where $N$ denotes the total number of Gaussian kernels.

Specifically, the covariance matrix $\boldsymbol{\Sigma}$ is decomposed into a rotation matrix $\mathbf{R} \in \mathbb{R}^{2 \times 2}$ and a scaling matrix $\mathbf{S}\in \mathbb{R}^{2 \times 2}$:
\begin{align}
\label{eq:sigma}
\boldsymbol{\Sigma} = (\mathbf{R} \mathbf{S})(\mathbf{R} \mathbf{S})^{\mathrm{T}},
\end{align}
where 
\begin{align}
\label{eq:RS}
\mathbf{R} = \begin{bmatrix}
\cos \rho & -\sin \rho\\
\sin \rho & \cos \rho\\
\end{bmatrix}, 
\ \mathbf{S} = \begin{bmatrix}
\sigma_x & 0 \\
0 & \sigma_y\\
\end{bmatrix},
\end{align}
where $\rho$ denotes the rotation angle, while $\sigma_x$ and $\sigma_y$ represent the scaling factors along the two principal axes. Hence, each Gaussian kernel can be compactly reparameterized as $G=(\mu,\xi,\rho, \sigma_x,\sigma_y, \mathbf{c})$.

\subsection{2DGS-based Semantic Segmentation}
\rerev{Motivated by the efficacy of 2D Gaussian Splatting (2DGS) in precise boundary reconstruction, we aim to leverage continuous Gaussian fields to mitigate the boundary-related limitations of directly manipulating discrete feature representations in existing methods.}
To this end, we explore a semantic segmentation framework grounded in the 2DGS formulation.

\textbf{Framework Overview.} Following the prevailing encoder-decoder paradigm for semantic segmentation, given an input image $I$, a multi-scale backbone network (e.g., ResNet~\cite{he2016deep}) functions as the encoder to extract hierarchical feature representations. Typically, these discrete feature maps are directly aggregated by the decoder to predict the final segmentation mask. 
\rev{To mitigate boundary misalignment and jagged transitions arising from the direct manipulation of discrete feature representations, we introduce a 2DGS-based intermediate representation module between the encoder and decoder. The module transforms the discrete encoder features into an explicit continuous Gaussian field and subsequently renders it onto the finite target grid expected by the downstream decoder. This preserves compatibility with existing encoder-decoder architectures without modifying their grid-based decoders. Leveraging the anisotropic flexibility of 2D Gaussian primitives, the resulting Gaussian field models spatial continuity and boundary structures, enabling the decoder to yield high-quality semantic segmentation masks.}

\textbf{2DGS Module.} The primary objective of this module is to map the discrete feature map $X^{lr}$ into a continuous Gaussian field. Accordingly, the core task lies in dynamically generating a customized Gaussian kernel for each spatial location $\boldsymbol{\mu}$. To facilitate this process and enhance optimization efficiency in continuous fields, drawing inspiration from \cite{hu2025gaussiansr}, we maintain a kernel bank containing $M$ learnable Gaussian kernels, where each kernel is parameterized by $(\sigma_x, \sigma_y, \rho, \xi)$, 
\rev{and initialize them using our proposed Gaussian radial basis approximation strategy to provide a well-conditioned starting point for stable Gaussian-field optimization.}
Mechanistically, as illustrated in Fig.~\ref{fig:framework}, at each position $\boldsymbol{\mu}$ on the low-resolution grid, the feature ${X}^{lr}$ is processed by a lightweight convolution layer and a Gumbel-Softmax function. This operation produces $M$ weights (Adaptive Kernel Weights) for each spatial location, each quantifying the relevance of a corresponding prototype in the bank. These weights are subsequently employed to linearly aggregate the constituent parameters of the prototypes, enabling each feature point to adaptively generate a Gaussian kernel tailored to its local context. 
With the set of adaptive Gaussian kernels obtained, the module derives the continuous feature field by aggregating these primitives via a splatting mechanism.
Formally, the continuous Gaussian feature field at any spatial coordinate $p$ is derived by aggregating contributions from all relevant Gaussian kernels. This process constructs a continuous Gaussian field, 
denoted as $\hat{X}_{\text{2DGS}}$, and is formulated as:
\[
\hat{X}_{\text{2DGS}}(p) = \sum_{i=1}^{N} \mathbf{v}_i \cdot f(p \mid \boldsymbol{\mu}_i, \xi_i, \boldsymbol{\Sigma}_i),
\]

where \(N\) denotes the number of kernels, while \(\mathbf{v}_i\) is the feature vector representing the $i$-th Gaussian kernel \(G_i\). \(f(\cdot)\) essentially quantifies the influence of \(G_i\) at \(p\). 

\textbf{Limitation.} While integrating 2DGS into encoder-decoder segmentation frameworks as described above is conceptually straightforward, it exposes two fundamental challenges. 
(1) The lack of fine-grained information in low-resolution feature maps compromises the fidelity of the continuous field representation. 
Standard downsampling operations within the encoder inevitably induce loss of high-frequency spatial details~\cite{chen2024frequency}. Consequently, the resulting low-resolution feature maps lack the structural granularity required to support a high-precision continuous representation. Critically, while the basic 2DGS module bridges the discrete-continuous gap, it operates on these compressed features and cannot inherently recover the fine-grained information already discarded during encoding. This deficiency directly limits the model's capacity to represent intricate structures within the continuous field.
(2) Although 2DGS offers geometric flexibility through adaptive scaling and rotation, the Gaussian function itself exhibits an inherent low-pass characteristic. This property tends to attenuate high-frequency signal components. 
{Consequently, even when the kernels are optimally aligned with object boundaries, the intrinsic smoothness of the Gaussian distribution tends to over-smooth rapid intensity transitions, thereby constraining the model's capacity to represent sharp boundaries and fine-grained details.}
\rev{These two limitations motivate the subsequent components of GSSeg: Cross-Layer Alternating Global Scanning enriches the features used for Gaussian primitive generation, whereas Spatial Uncertainty-Aware Resampling refines high-frequency structures in the rendered Gaussian features.}

\begin{figure}[t]
    \centering
    \includegraphics[width=1.0\linewidth]{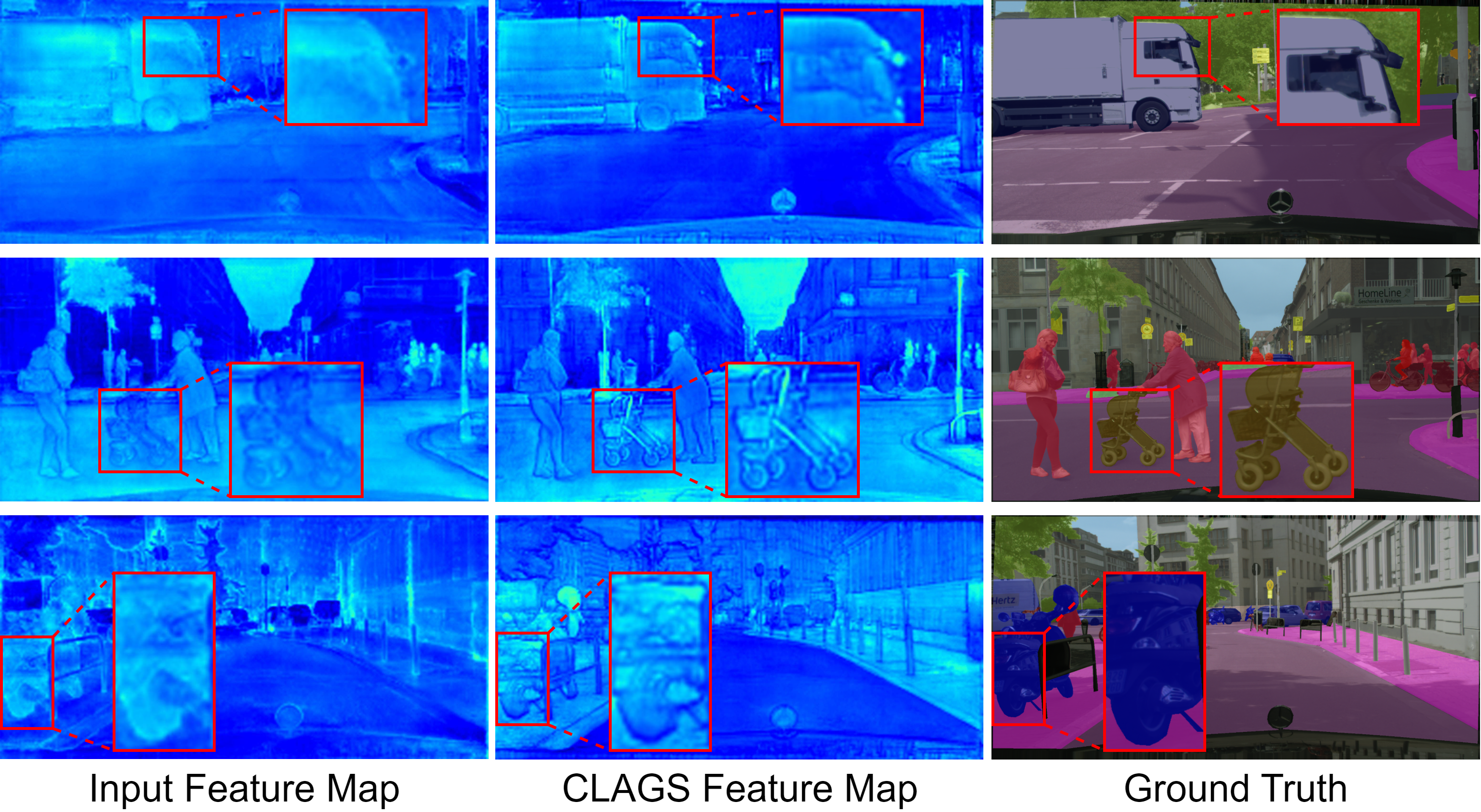}
    \caption{Visualization of globally and cross-layer enhanced features. The first column shows the input module features, the second column presents the features enhanced by the CLAGS module, and the third column shows the corresponding ground truth. The CLAGS module effectively enhances fine-grained information.}
    \label{fig:clags}
\end{figure}

\subsection{Cross-Layer Alternating Global Scanning}
{While integrating 2DGS into an encoder-decoder based semantic segmentation framework is conceptually direct, a primary challenge arises from the loss of fine-grained spatial information in encoded low-resolution feature maps, which compromises the representational fidelity of the downstream continuous field. To mitigate this, we introduce a \textit{Cross-Layer Alternating Global Scanning} (CLAGS) module before the continuous field is constructed. CLAGS leverages State Space Models (SSMs) to perform causal sequence modeling over multi-scale feature neighborhoods via alternating scanning patterns. As shown in Fig.~\ref{fig:clags}, this process recovers attenuated high-frequency details and establishes global contextual awareness, resulting in an enriched feature representation that robustly guides the adaptive generation of Gaussian kernels.}

To achieve this, we primarily exploit the inherent spatial correspondence between hierarchical representations: each position in $X^{lr}$ maps to a local neighborhood of $s^2$ points in $X^{hr}$. As illustrated in Fig.~\ref{fig:framework} (top-left), this spatial link forms the structural foundation for our cross-layer interaction scheme.

Based on this foundation, we implement a cross-layer alternating scanning to unify these features into a coherent sequence. Specifically, given the high-resolution shallow features $X^{hr} \in \mathbb{R}^{C_{hr} \times sH \times sW}$ and low-resolution deep features $X^{lr} \in \mathbb{R}^{C_{lr} \times H \times W}$ (where $s$ is the scale factor), both representations first undergo channel alignment via linear projection (Linear) and depth-wise convolution (DWConv). 
We then perform grouped scanning on $X^{hr}$ using non-overlapping $s \times s$ windows to form a set of 1D local subsequences. Subsequently, in a pivotal step, each feature vector from $X^{lr}$ is appended to the tail of its corresponding $X^{hr}$ subsequence, and these augmented subsequences are concatenated in scan order. This process constructs a single long sequence characterized by an interleaved structure, where high-resolution neighborhood context periodically alternates with the target low-resolution feature. This sequence is then fed into an S6 block~\cite{gu2024mamba} to model global and cross-level dependencies.
After processing, we extract the representations belonging to $X^{lr}$ from the output sequence based on the scanning order, and restore them to their original spatial order, producing the updated feature map.

To further enhance this process, following the common practice in Vision Mamba \cite{liu2024vmamba,zhao2024rs,yang2024plainmamba} while maintaining a lightweight implementation, we adopt two scanning orders-horizontal raster scan and vertical raster scan. The resulting feature maps are merged via element-wise addition, yielding the globally and cross-layer enhanced representation $\tilde{X}^{lr} \in \mathbb{R}^{C_{lr} \times H \times W}$. As observed in Fig.~\ref{fig:clags}, compared with the input features, the CLAGS module demonstrates a clear advantage in enhancing fine-grained detail. For instance, when representing vehicles with intricate structures, the original features lack clarity, whereas incorporating the CLAGS module effectively enriches fine-grained details, which is crucial for the subsequent construction of Gaussian fields.


\begin{figure}[t]
    \centering
    \includegraphics[width=1.0\linewidth]{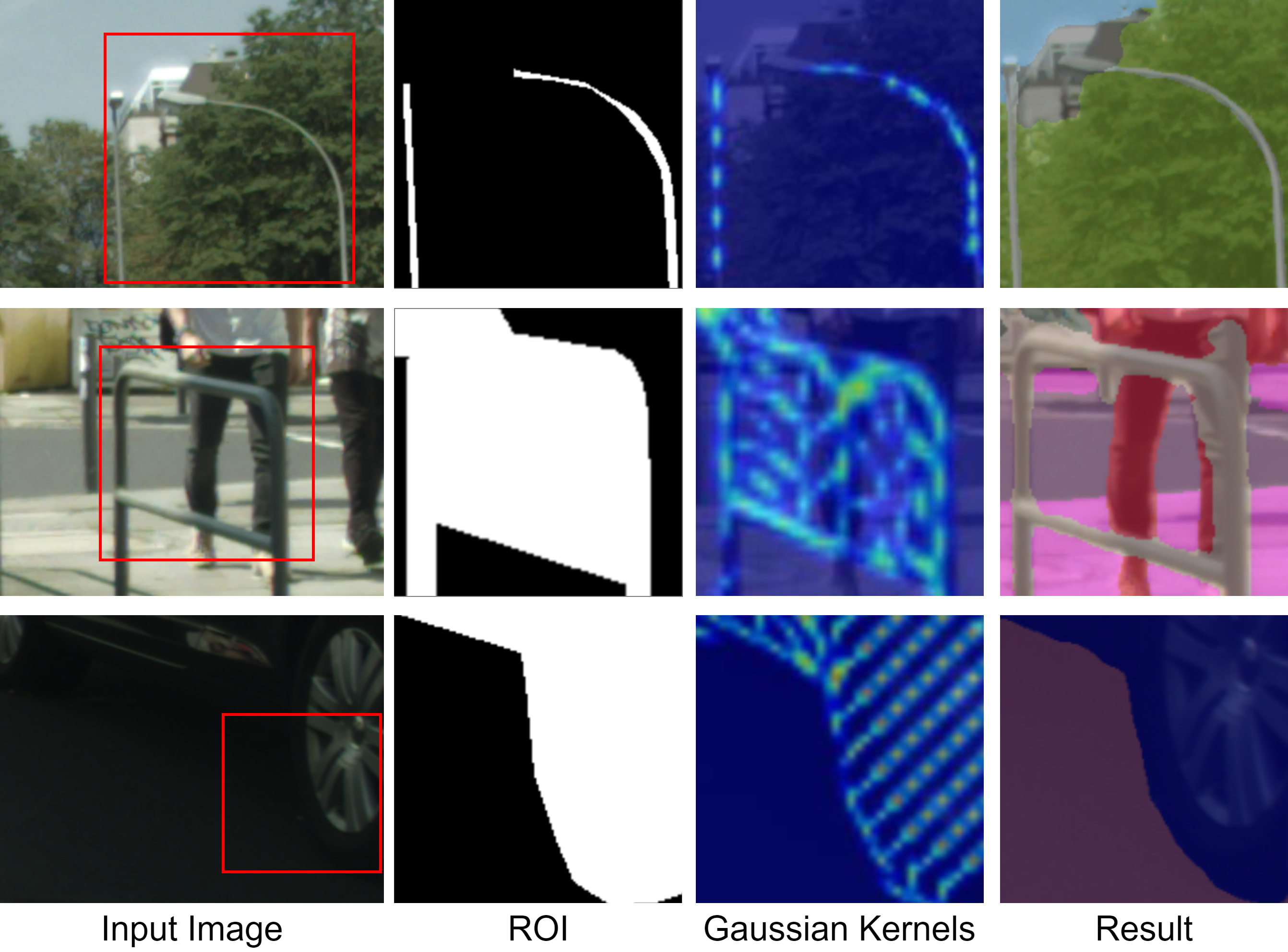}
    \caption{Visualization of Gaussian kernels. From left to right: the input image, the region of interest (ROI) mask that highlights the foreground area for clearer visualization of the kernel distribution, the Gaussian kernels visualized as a heatmap, and the corresponding segmentation result. Since Gaussian kernels inevitably overlap in the continuous Gaussian field, only a subset of kernels is shown at fixed intervals for clarity. Please zoom in for a better view. }
    \label{fig:kernerl}
\end{figure}

Next, the fine-grained enhanced representation $\tilde{X}^{lr}$ produced by the CLAGS module is fed into the 2DGS module to guide the generation of adaptive Gaussian kernels tailored to its context. 
In this generation phase, as illustrated in Fig.~\ref{fig:framework}, $\tilde{X}^{lr}$ is processed by a lightweight convolution layer followed by a Gumbel-Softmax activation to predict adaptive mixing weights, which drive the aggregation of Gaussian prototypes from the bank to render the continuous representation $\hat{X}_{\text{2DGS}}$. Benefiting from the enriched fine-grained structural cues encoded in $\tilde{X}^{lr}$, the generated Gaussian kernels better adapt to object boundaries.
In Fig.~\ref{fig:kernerl}, each feature point adaptively generates a Gaussian kernel consistent with the local geometric structure. For instance, the Gaussian kernels on the first row are aligned along the orientation of the street lamp, while those in the second and third rows conform to the object contours.

\subsection{Spatial Uncertainty-Aware Resampling}
\begin{figure}[t]
    \centering
    \includegraphics[width=1.0\linewidth]{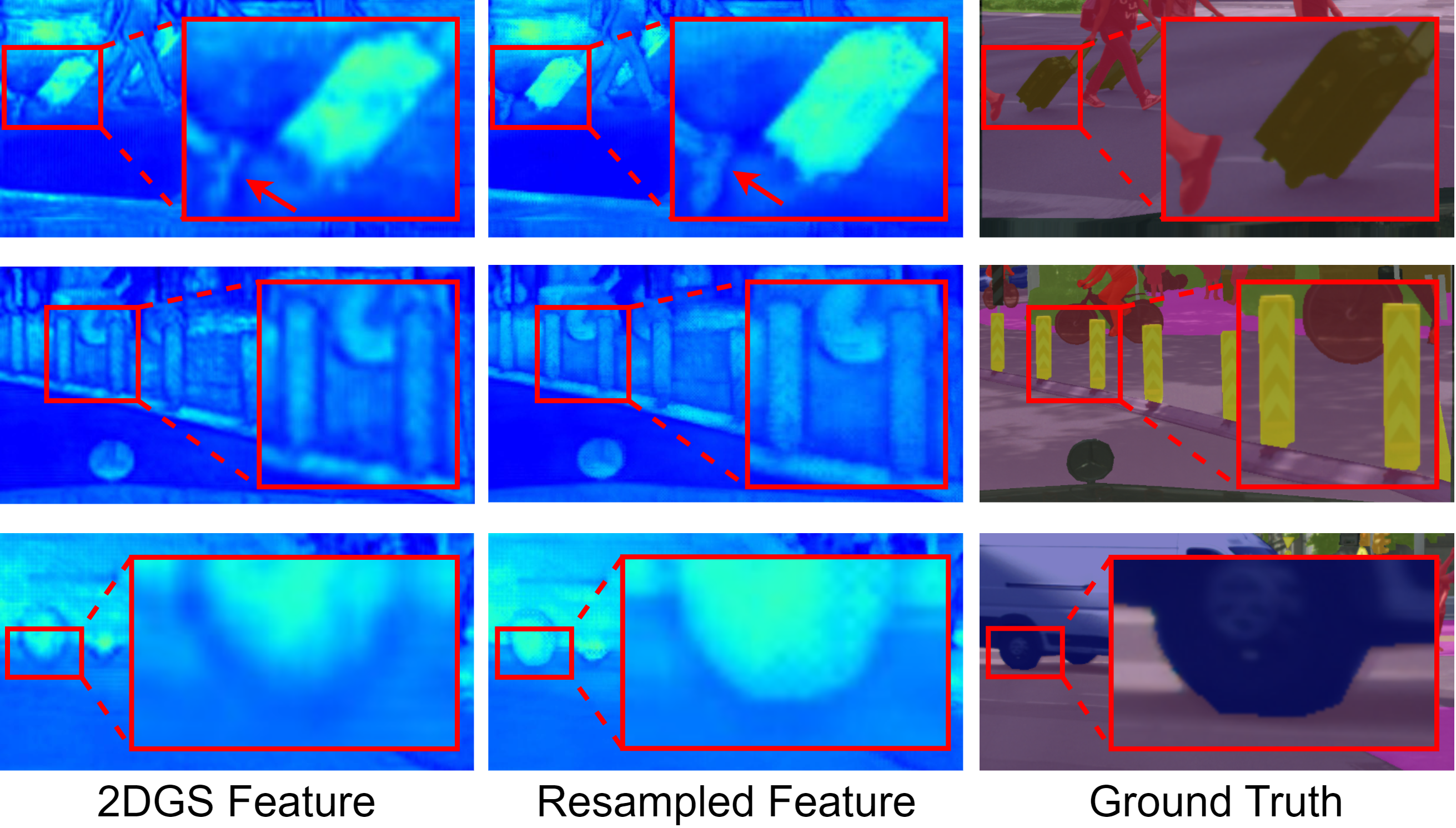}
    \caption{Visualization of Spatial Uncertainty-Aware Resampling results. The first column shows the input module features (2DGS Feature), the second column presents the features refined by the Resampling operation, and the third column corresponds to the ground truth. The resampling operation enhances high-frequency components by filling in missing details and producing sharper boundaries.
    }
    \label{fig:resample}
\end{figure}

{While 2DGS provides geometric flexibility through adaptive kernel scaling and rotation, the inherent low-pass characteristic of the Gaussian function attenuates high-frequency signals, limiting its capacity to represent sharp boundaries and fine details. To address this limitation, we introduce a spatial uncertainty-aware resampling mechanism. This module employs a lightweight \textit{Resolution Bias Estimation} (RBE) block to quantify the local susceptibility of the feature field to detail loss. The resulting bias map guides an \textit{Offset Estimator} to concentrate refinement on high-uncertainty regions, enabling the targeted recovery of high-frequency components, as visually demonstrated in Fig.~\ref{fig:resample}.}

\subsubsection{Resolution Bias Estimation}


To direct the offset estimator toward regions most susceptible to detail loss, inspired by \cite{qin2025boosting}, we incorporate a resolution bias estimation technique. This mechanism quantifies spatial uncertainty by measuring the local sensitivity to high-resolution structures. As shown in Fig.~\ref{fig:framework}, we first upsample the low-resolution feature map \(X^{lr}\) via bilinear interpolation to match the spatial dimensions of \(X^{hr}\). A lightweight convolution layer aligns the channel dimensions. The absolute difference between the aligned upsampled features and the original high-resolution features \(X^{hr}\) serves as the initial resolution bias map:
\begin{align}
    \mathcal{B}_{\text{base}} = \left| X^{hr} - \text{Conv}\bigl(\text{Bilinear}(X^{lr})\bigr) \right|.
\end{align}

Given the high dimensionality of $\mathcal{B}_{\text{base}} \in \mathbb{R}^{C_{hr} \times sH \times sW}$, direct usage by the offset estimator would incur substantial computational cost. To compress this representation, we apply both average pooling and max pooling along the channel dimension, extracting two complementary descriptors. Since $\mathcal{B}_{\text{base}}$ encodes high-frequency residuals, average pooling provides a stable summary of boundary structures, while max pooling captures finer, more localized details-albeit with higher sensitivity to noise. These two descriptors are then fused via a convolutional layer to produce the final resolution bias map:
\begin{equation}
\label{eq:REB}
\mathcal{B} = \text{Conv}(\text{Concat}(\text{AvgPool}(\mathcal{B}_{\text{base}}), \ \text{MaxPool}(\mathcal{B}_{\text{base}}))),
\end{equation}

\subsubsection{Offset Estimator}
To estimate precise sampling offsets by leveraging multi-scale cues and uncertainty guidance, we design a lightweight offset estimator drawing inspiration from \cite{liu2023learning,chen2024frequency}. This module is constructed with two $3 \times 3$ convolution layers, and the operation is formally expressed as:
\begin{equation}
\label{eq:resample}
\begin{aligned}
&\mathcal{O}^{lr} = \text{Conv}(X^{lr}), \\
&\mathcal{O}^{hr} = \text{Conv}(X^{hr} || \mathcal{B}), \\
&\mathcal{O} = \mathcal{O}^{hr} + \text{PixelShuffle}(\mathcal{O}^{lr}), \\
\end{aligned}
\end{equation}
where $\mathcal{O}^{hr} \in  \mathbb{R}^{2G \times sH \times sW}$ denotes the offset map predicted from the high-resolution feature $X^{hr}$,  $\mathcal{O}^{lr} \in  \mathbb{R}^{2s^2G \times H \times W}$ represents the offset prediction from the low-resolution feature $X^{lr}$, $\mathcal{O}$ denotes the final predicted offset, and $G$ is the number of offset groups.

Subsequently, employing the predicted offsets $\mathcal{O}$ to derive the sampling coordinates, we execute the spatial resampling to adjust the 2DGS representation $\hat{X}_{2DGS}$, yielding the final refined result $\hat{X}$. Specifically, this is achieved by mapping each target location to a shifted coordinate in the source feature space based on the estimated offsets, thereby sampling the corresponding feature values.
As visualized in Fig.~\ref{fig:resample}, compared with the input features, the spatial uncertainty-aware resampling effectively enhances high-frequency details, specifically by filling in missing structures and sharpening boundaries. This alleviates the inherent limitation of 2DGS in representing high-frequency information, thereby fully unleashing its representation potential.


\subsection{Gaussian Radial Basis Approximation Initialization}

While representing features via 2DGS offers conceptual elegance, direct optimization in this space is known to be highly complex and sensitive, often leading to unstable training or convergence failure~\cite{peng2025pixel}. To address this, we introduce a simple yet effective initialization strategy for the Gaussian kernels, inspired by Gaussian radial basis function interpolation.

Our strategy imposes an inductive bias of spatial smoothness and linearly decaying influence, analogous to linear interpolation. We initialize all kernels with identical isotropic parameters. The core principle is that the influence of a kernel at the midpoint between two adjacent sampling points should decay to a predefined weight $\omega \in (0,1)$. This leads to the following initialization constraints:
\begin{equation}
\label{eq:init1}
\begin{cases}
\rho = 0, \\
\sigma_x = \sigma_y, \\
f\left(p \mid G\right) = \omega, \quad \text{for } \|p - \mu\| = s/2,
\end{cases}
\end{equation}
where $s$ is the feature stride (scale ratio). Using the Gaussian formulation in Eq.~\ref{eq:gaussian}, the scaling factor is derived as:
\begin{align}
\label{eq:init2}
\sigma_x = \sigma_y = \sqrt{\frac{s^2}{-8 \ln \omega}}.
\end{align}
For instance, with a stride $s=2$ and a midpoint weight $\omega = 1/2$, the initialized scale is $\sigma_x = \sigma_y \approx 0.849$.

\begin{figure}[t]
    \centering
    \includegraphics[width=0.8\linewidth]{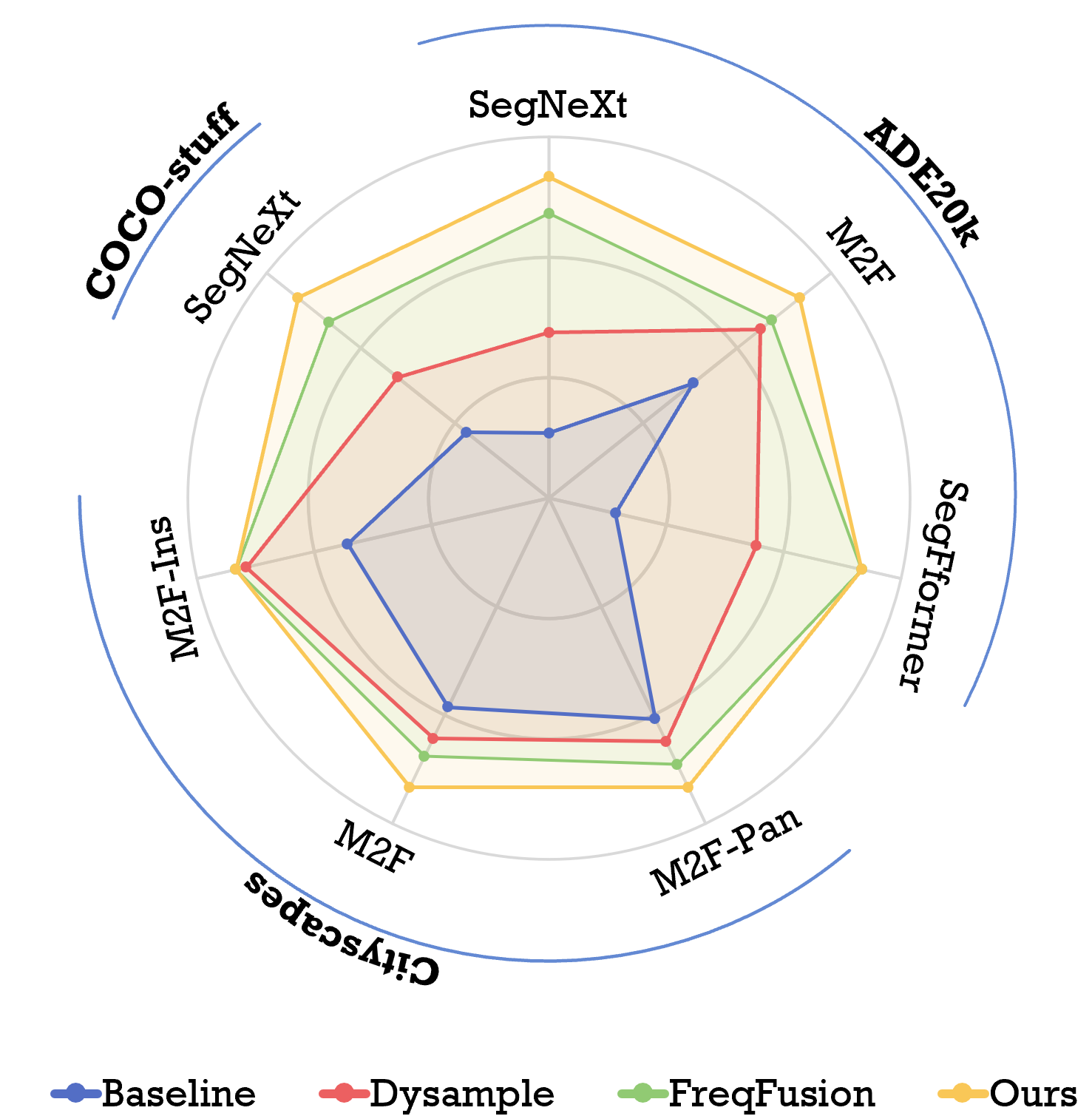}
    \caption{Compared to off-the-shelf feature representation methods including Dysample~\cite{liu2023learning} and FreqFusion~\cite{chen2024frequency}, 
    \rerev{our proposed approach achieves consistently competitive segmentation performance when being integrated with various segmentation architectures}
    (i.e., SegNeXt~\cite{guo2022segnext}, Mask2Former~\cite{cheng2022masked}, SegFormer~\cite{xie2021segformer}) and evaluated across multiple benchmarks including ADE20K~\cite{zhou2017scene}, Cityscapes~\cite{cordts2016cityscapes}, and COCO-Stuff~\cite{caesar2018coco}. For better view, the results of different models and datasets are normalized in comparison.
    }
    \label{fig:radar}
\end{figure}
\section{Experiments}
\label{sec:Experiments}

To demonstrate the universality and effectiveness of our method, we conduct a comprehensive evaluation on mainstream semantic segmentation benchmarks, as outlined in Fig.~\ref{fig:radar}.  
Furthermore, we extend the evaluation scope to encompass high-resolution and fine-grained semantic segmentation, instance segmentation, and panoptic segmentation, verifying its robust adaptability while highlighting its effectiveness in precise boundary representation.

\subsection{Experimental Settings}
\subsubsection{Datasets}
We evaluate our method on several widely-used and challenging benchmarks, including Cityscapes~\cite{cordts2016cityscapes}, ADE20K~\cite{zhou2017scene}, COCO-Stuff~\cite{caesar2018coco}, and MaSS13K~\cite{xie2025mass13k}, which vary substantially in dataset scale, semantic category diversity, and scene complexity.
\begin{itemize}
    \item \textbf{Cityscapes} is an urban scene understanding dataset comprising 19 semantic categories. It provides 5,000 high-resolution images ($2048 \times 1024$) with fine annotations, split into 2,975 for training, 500 for validation, and 1,525 for testing.
    \item \textbf{ADE20K} is a challenging scene parsing dataset with 150 semantic classes. It consists of 20,210 training images, 2,000 validation images, and 3,352 test images.
    \item \textbf{COCO-Stuff} extends the COCO dataset with pixel-level ``stuff" annotations across 172 semantic categories. It includes approximately 164k images in total, with standard splits of 118k for training, 5k for validation, and 20k each for test-dev and test-challenge.
    \item \textbf{MaSS13K} is a high-resolution (4K) dataset designed for high-fidelity semantic segmentation. It contains 7 categories (human, vegetation, ground, sky, water, building, and others) and 13,348 images annotated with matting-level precision. Its annotations exhibit substantially higher mask complexity than conventional datasets. The official split consists of 11,348 training, 500 validation, and 1,500 test images.
\end{itemize}

\subsubsection{Evaluation Metrics}
We evaluate our model across multiple tasks using standard metrics.
\rev{For \textit{semantic segmentation}, we report \textbf{mIoU}~\cite{everingham2015pascal} for region-level accuracy, \textbf{BIoU}~\cite{cheng2021boundary} for overlap within a narrow band around object boundaries, and \textbf{BF-score}~\cite{martin2004learning,zhang2021refinemask} for boundary matching under a predefined spatial tolerance.}
For \textit{instance segmentation}, the model performance is evaluated using the standard \textbf{AP} metric~\cite{lin2014microsoft}.
For \textit{panoptic segmentation}, following the setting of Mask2Former~\cite{cheng2022masked}, we adopt \textbf{PQ}~\cite{kirillov2019panoptic}, 
and further report \textbf{$\text{AP}^{\text{Th}}_{\text{pan}}$} which is the AP metric evaluated on the ``thing" categories using instance segmentation annotations, as well as \textbf{$\text{mIoU}_{\text{pan}}$} which is the mIoU for semantic segmentation by merging instance masks from the same category, of the same model trained \textit{only} with panoptic segmentation annotations. 
Additionally, we report the number of \textbf{GFLOPs}, \textbf{Parameters}, and \textbf{Inference Speed} to provide a comprehensive comparison of the model’s computational complexity and deployment efficiency.

\subsubsection{Implementation Details}
{GSSeg is implemented in PyTorch 1.13.1 with CUDA 11.6. All experiments are conducted on two NVIDIA GeForce RTX 3090 GPUs.}
During evaluation, our proposed components are integrated into existing segmentation framework, including SegFormer~\cite{xie2021segformer}, Mask2Former~\cite{cheng2022masked}, SegNeXt~\cite{guo2022segnext}, and MaSSFormer~\cite{xie2025mass13k}, while retaining their original training protocols. For SegFormer~\cite{xie2021segformer} and SegNeXt~\cite{guo2022segnext}, we employ standard data augmentations: random horizontal flipping, random resizing with a ratio range of $[0.5, 2.0]$, and random cropping to $1024\times 1024$ for Cityscapes and $512\times 512$ for ADE20K and COCO-Stuff. The batch size is set to 8 for Cityscapes and 16 for all other datasets. Optimization is performed with AdamW~\cite{loshchilov2017decoupled}, using an initial learning rate of $6\times 10^{-5}$ and a polynomial learning rate decay schedule. The model is trained for 160K iterations on ADE20K and Cityscapes, and for 80K iterations on COCO-Stuff. 
The offset estimator employs four offset groups ($G=4$), a scaling factor of $0.25$ applied to predicted offsets, and no \texttt{tanh} activation to avoid constraining the offset range.

\begin{figure*}[t]
    \centering
    \includegraphics[width=1\linewidth]{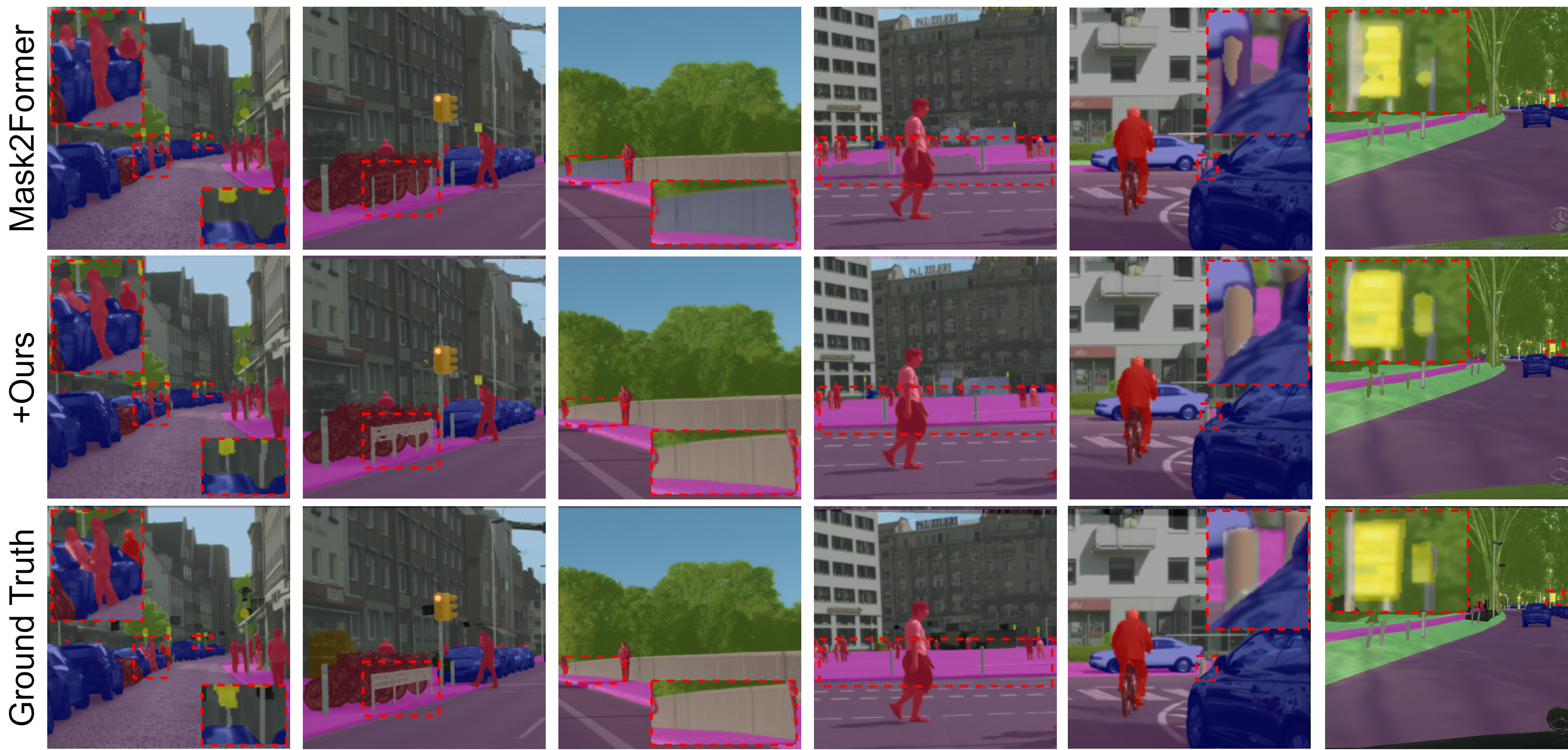}
    \caption{Visualization on the Cityscapes~\cite{cordts2016cityscapes} validation set. Compared with the vanilla model Mask2Former (row one), the method we proposed has consistently improved the accuracy of the segmentation.}
    \label{fig:seg_result}
\end{figure*}

\begin{figure*}[t]
    \centering
    \includegraphics[width=1\linewidth]{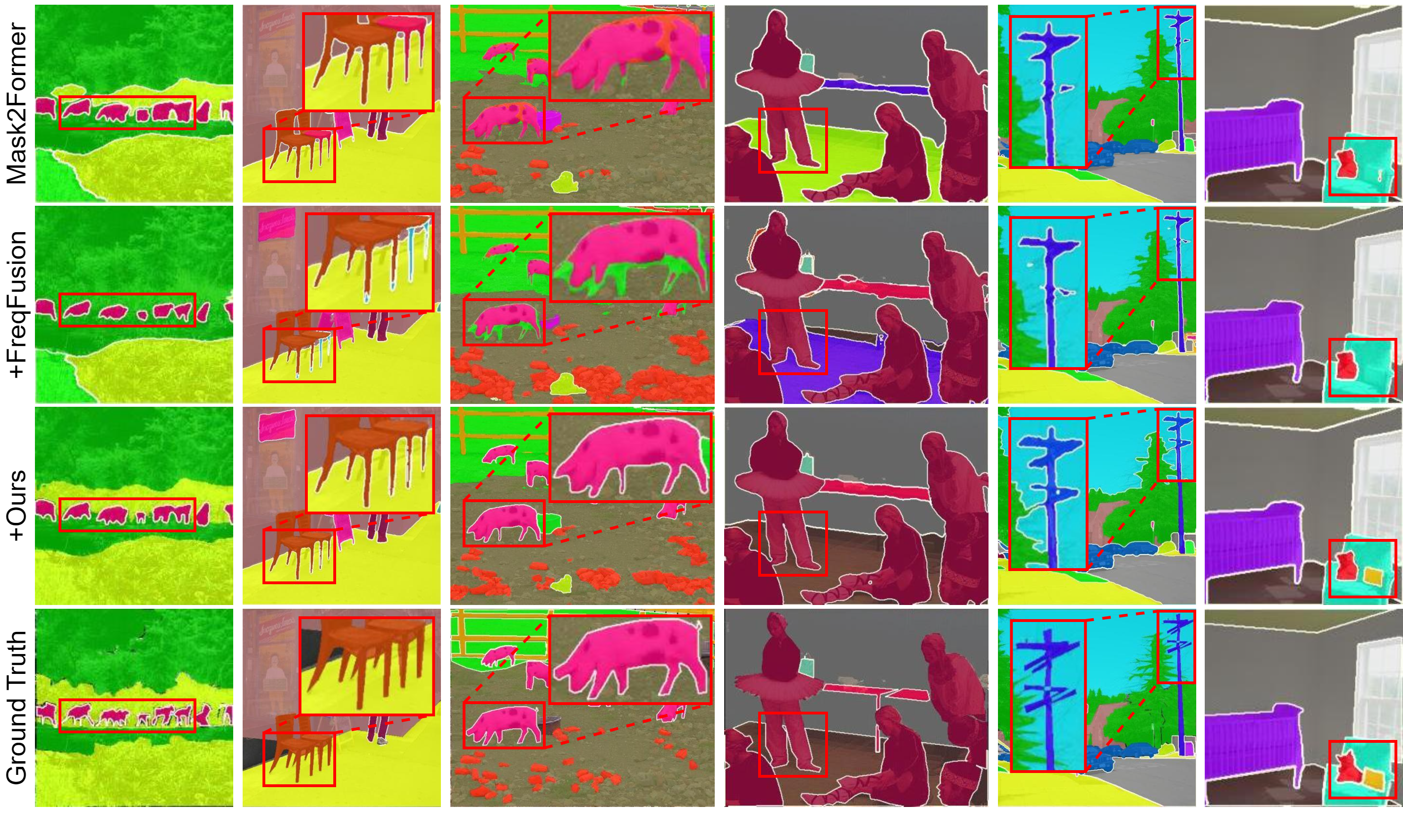}
    \caption{Visualization on the ADE20K~\cite{zhou2017scene} validation set. Compared with the vanilla model Mask2Former (row one) and the current state-of-the-art method FreqFusion~\cite{chen2024frequency} (row two), the method we proposed has consistently improved the accuracy of the segmentation.}
    \label{fig:seg_result_ade}
\end{figure*}

\begin{figure*}[t]
    \centering
    \includegraphics[width=1\linewidth]{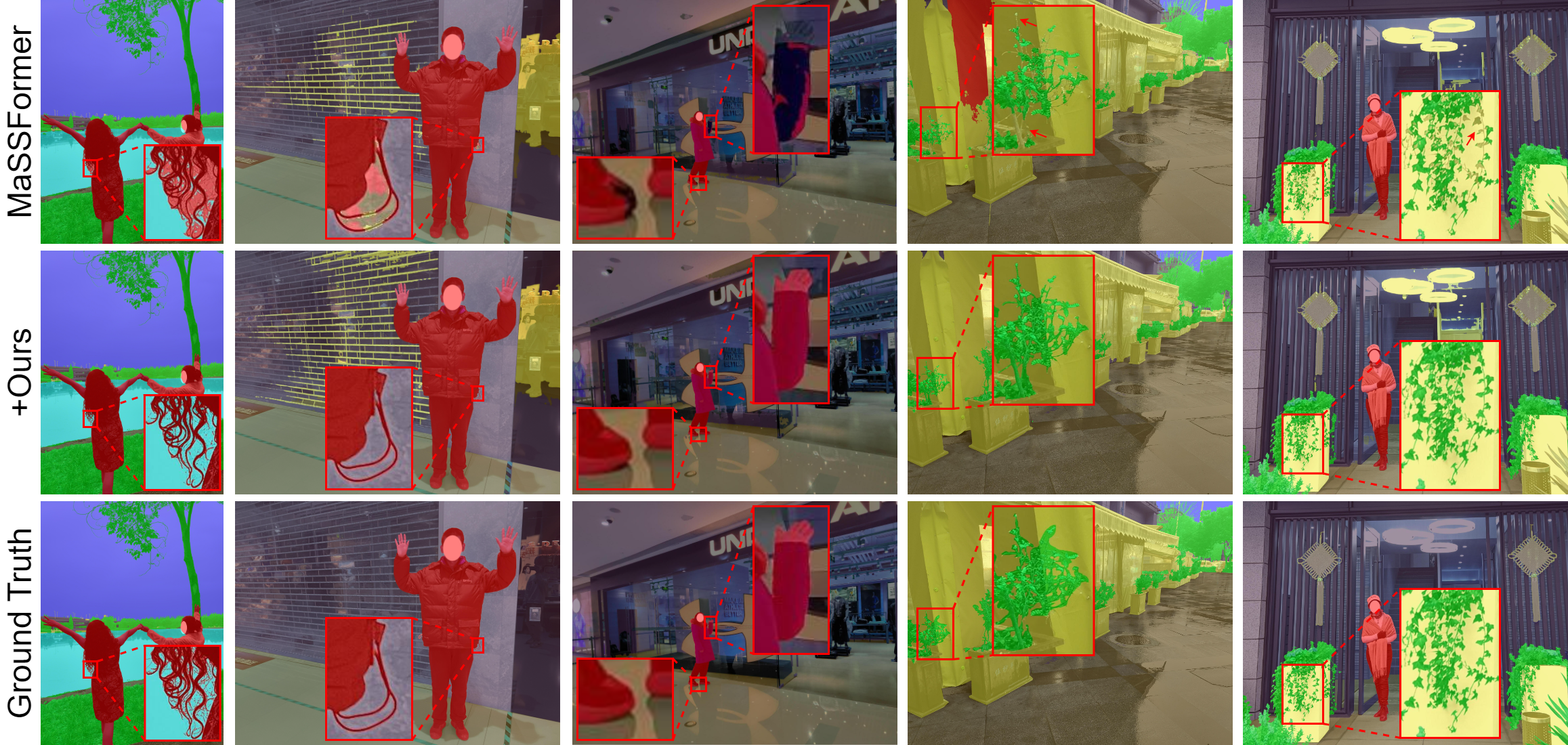}
    \caption{Visualization results on the high-resolution, matting-level dataset MaSS13K. Compared with the baseline MASSFormer (first row), our proposed method improves segmentation accuracy, particularly for fine-grained and detail-rich objects.}
    \label{fig:seg_result_mass}
\end{figure*}

\begin{table}[t]
  \centering
  \caption{Comparison with recent state-of-the art methods on the validation set of ADE20K~\cite{zhou2017scene} in terms of mIoU.}
  \label{tab:total-ade}
  \setlength{\tabcolsep}{8pt}
  \begin{tabular}{l|c|c|c}
\toprule Method &
\makecell[c]{SegNeXt-T}  &
\makecell[c] {M2F-SwinB } &
\makecell[c]{SegFormer-B1}
\\ \midrule  
Bilinear  & 41.1  & 53.9 & 41.7\\ 
+ CARAFE~\cite{wang2021carafe++}  & - & 53.9 & 42.8\\ 
+ IndexNet~\cite{lu2019indices}  & - & 54.7 & 41.5\\ 
+ A2U~\cite{dai2021learning}  & - & 54.4 & 41.5\\ 
+ SAPA-B~\cite{lu2022sapa}  & 42.2 & 55.0 & 43.2\\ 
+ Dysample+~\cite{liu2023learning}  & 42.2 & - & 43.3\\ 
+ FreqFusion~\cite{chen2024frequency}  & 43.5  & 55.3 & \textbf{44.5}\\ \midrule 
\rowcolor{gray!20}
+ Ours  & \textbf{43.9 (+2.8)} & \textbf{55.8 (+1.9)} & \textbf{44.5 (+2.8)} \\ 
\bottomrule
\end{tabular}
\end{table}

\begin{table}[t]
  \centering
  \caption{Semantic segmentation comparison results on the validation set of Cityscapes~\cite{cordts2016cityscapes}.}
  \label{tab:city-total}
  \setlength{\tabcolsep}{10pt}
  \begin{tabular}{l|l|c}
\toprule Method & Backbone & mIoU \\ \midrule 
AlignSeg~\cite{huang2021alignseg} & ResNet-50 & 78.5 \\
IFA~\cite{hu2022learning} & ResNet-50 & 78.0 \\
SFN~\cite{li2024sfnet} & ResNet-50 & 79.2 \\
FaPN~\cite{huang2021fapn} & ResNet-50 & 80.0 \\
Mask2Former~\cite{cheng2022masked} & ResNet-50 & 79.4 \\
\midrule
FaPN~\cite{huang2021fapn} & ResNet-101 & 80.1 \\
Mask2Former~\cite{cheng2022masked} & ResNet-101 & 80.1 \\
\midrule
Mask2Former + DCNv2~\cite{zhu2019deformable} & ResNet-50 & 80.4 \\
Mask2Former + Dysample+~\cite{liu2023learning} & ResNet-50 & 80.3 \\
Mask2Former + FreqFusion~\cite{chen2024frequency} & ResNet-50 & 80.5 \\
Mask2Former + FADC~\cite{chen2024frequency_cvpr} & ResNet-50 & 80.6 \\
Mask2Former + FDConv~\cite{chen2025frequency} & ResNet-50 & 80.4 \\
\midrule 
\rowcolor{gray!20}
Mask2Former + Ours & ResNet-50 & \textbf{81.2 (+1.8)} \\ 
\bottomrule
\end{tabular}
\end{table}

\subsection{Semantic Segmentation}
\textbf{ADE20K.} We benchmark our method against a comprehensive set of state-of-the-art feature representation methods, covering diverse mechanisms. These include dynamic kernel-based methods (e.g., CARAFE~\cite{wang2021carafe++}, A2U~\cite{dai2021learning}, SAPA-B~\cite{lu2022sapa}, IndexNet~\cite{lu2019indices}), sampling-based methods (e.g., Dysample+~\cite{liu2023learning}), and recent feature fusion techniques (e.g., FreqFusion~\cite{chen2024frequency}).
As shown in Table \ref{tab:total-ade}, our method consistently yields performance improvements when integrated with various popular segmentation architectures on the ADE20K dataset. 
These improvements are consistently observed across widely adopted segmentation models, including SegNeXt-T~\cite{guo2022segnext}, Mask2Former-Swin-Base~\cite{cheng2022masked} (short as M2F-SwinB in the table), and SegFormer-B1~\cite{xie2021segformer}, despite their architectural differences. Specifically, SegNeXt-T~\cite{guo2022segnext} is built on a lightweight convolutional backbone with a simple semantic decoder; M2F-SwinB employs a powerful Swin-Base~\cite{liu2021swin} and a query-based mask decoder; while SegFormer-B1 adopts a Transformer-CNN hybrid backbone with a minimalist MLP head. 
Notably, incorporating our model into the baselines SegNeXt and SegFormer achieves a 2.8 mIoU gain, while it achieves a 1.9 mIoU gain on Mask2Former. 
\rerev{On SegFormer-B1, GSSeg matches FreqFusion at 44.5 mIoU.}
\rev{Regardless of the backbone strength or decoder complexity, our method consistently yields notable gains across all configurations, validating its strong generalization ability and architectural compatibility with various segmentation paradigms.}

\textbf{Cityscapes.} We investigate the performance of our method when integrated into the state-of-the-art Mask2Former framework on the Cityscapes dataset~\cite{cordts2016cityscapes}. To provide a clear positioning, we compare our integration against a diverse set of baselines, ranging from established offset-based approaches (e.g., AlignSeg~\cite{huang2021alignseg}, SFNet~\cite{li2024sfnet}, FaPN~\cite{huang2021fapn}, IFA~\cite{hu2022learning}) to the original Mask2Former and its variants equipped with recent advanced operators (e.g., Dysample~\cite{liu2023learning}, DCNv2~\cite{zhu2019deformable}, FreqFusion~\cite{chen2024frequency}, FADC~\cite{chen2024frequency_cvpr}, and FDConv~\cite{chen2025frequency}).
As reported in Table~\ref{tab:city-total}, our approach maintains superior performance even with a lightweight ResNet-50~\cite{he2016deep} backbone, surpassing methods built upon the significantly heavier ResNet-101~\cite{he2016deep} by 1.1 mIoU.

\begin{table}[t]
  \centering
  \footnotesize 
  \caption{Efficiency and performance comparison with recent state-of-the-art methods on COCO-stuff~\cite{caesar2018coco}. }
  \label{tab:segnext-coco}
  \setlength{\tabcolsep}{3pt}
  \begin{tabular}{l|c|c|c|c|c|c}
\toprule 
\multirow{2}{*}{Method} & {Params}  & {FLOPs} &{Inf. Spd.} & \multirow{2}{*}{mIoU} & \multirow{2}{*}{\rerev{BIoU}} & \multirow{2}{*}{\rerev{BF-score}} \\
& {(M)} & {(G)} & {(s)} & & &
\\ \midrule 
SegNeXt-T~\cite{guo2022segnext} & 4.26 & 6.59 & 0.019 & 38.7 & \rerev{25.1} & \rerev{39.2}\\  \midrule 
+ FADE~\cite{lu2022fade} & 4.35 & 6.74 & 0.021 & 39.9 &  \rerev{26.1}& \rerev{41.1}\\ 
+ SAPA-B~\cite{lu2022sapa} & 4.30 & 6.66 & 0.021 & 40.0 &  \rerev{26.1} & \rerev{41.0}\\ 
+ Dysample+~\cite{liu2023learning} & 4.30 & 6.62 & 0.021 & 39.6 & \rerev{25.8} & \rerev{40.2}\\ 
+ FreqFusion~\cite{chen2024frequency} & 4.44 & 7.03 & 0.025 & 40.5 & \rerev{26.3} & \rerev{40.9}\\ \midrule 
\rowcolor{gray!20}
+ Ours & 5.32 & 7.61 & 0.029 & \textbf{40.9} &  \rerev{\textbf{27.5}} & \rerev{\textbf{42.0}}\\ 
\bottomrule
\end{tabular}
\end{table}

\textbf{COCO-Stuff.}
\rev{In Table \ref{tab:segnext-coco}, we choose the recently popular and efficient segmentation SegNeXt-T~\cite{guo2022segnext} as the backbone and show that our method brings performance improvements comparing to the competing methods with moderate additional computational cost.}
As demonstrated, we report GFLOPs, parameter count (Params.), and inference speed (Inf. Spd.) to facilitate a clearer comparison of model efficiency. All models are tested on a single RTX 3090 with a resolution of $512 \times 512$. 
\rev{A more comprehensive system-level efficiency analysis, covering peak GPU memory consumption and memory-bandwidth utilization, is provided in the supplementary material.}

\textbf{Qualitative Results.} As shown in Figs.~\ref{fig:seg_result} and~\ref{fig:seg_result_ade}, we present the qualitative segmentation results on the Cityscapes~\cite{cordts2016cityscapes} and ADE20K~\cite{zhou2017scene} datasets. Visual results highlight that our method achieves more precise segmentation, particularly for fine-grained structures. 
Taking the first column of Fig.~\ref{fig:seg_result} as an example, our method accurately delineates the pedestrians while successfully identifying the distant, thin poles that are largely overlooked by the baseline. Furthermore, as shown in the second column of Fig.~\ref{fig:seg_result_ade}, our method not only accurately segments the slender chair legs, but also correctly identifies their semantic category, which is particularly challenging for ADE20K due to its diverse scenes and large number of semantic classes.
These examples further demonstrate that, compared to baseline, our approach produces clearer boundaries and preserves subtle details more accurately, while maintaining semantic consistency, resulting in outputs that are more consistent with the ground truth. 

\begin{table}[t]
  \centering
  \footnotesize 
  \caption{Quantitative evaluation on MaSS13K validation and test sets.}
  \label{tab:matting}
  \setlength{\tabcolsep}{7pt}
  \begin{tabular}{l|c|cc|cc}
\toprule 
\multirow{2}{*}{Method} & 
\multirow{2}{*}{Backbone} & 
\multicolumn{2}{c|}{MaSS-val} &
\multicolumn{2}{c}{MaSS-test} \\
 & & mIoU & BIoU &  mIoU & BIoU \\
\midrule  
MaSSFormer-Lite & ResNet-18  & 87.11  & 45.35 & 86.13 & 43.28 \\ 
\rowcolor{gray!20}
+ Ours & ResNet-18  & \textbf{87.14} & \textbf{46.19} & \textbf{86.68} & \textbf{45.85} \\ 
\midrule 
MaSSFormer & ResNet-50  & \textbf{88.97}  & 48.97 & \textbf{88.21} & 48.39 \\ 
\rowcolor{gray!20}
+ Ours & ResNet-50  & 88.54 & \textbf{49.55} & 88.09 & \textbf{48.95} \\

\bottomrule
\end{tabular}
\end{table}

\subsection{High-Resolution Matting-Level Semantic Segmentation}
To further demonstrate the superior capability of our method in representing fine-grained structures, we conduct segmentation experiments on the newly introduced and challenging matting-level dataset MaSS13K~\cite{xie2025mass13k}. We evaluate our approach by incorporating it into the state-of-the-art MaSSFormer~\cite{xie2025mass13k} framework, comparing performance directly against the original MaSSFormer-Lite and MaSSFormer baselines, which differ only in their backbones (ResNet-18 versus ResNet-50). 
As reported in Table \ref{tab:matting}, our method consistently improves boundary segmentation quality while maintaining competitive mIoU. Specifically, when applied to baseline MaSSFormer-Lite~\cite{xie2025mass13k}, we achieve a notable +2.57 BIoU improvement on the test set, demonstrating the strong capability of our approach in refining fine-grained object contours. Similarly, when combined with MaSSFormer, our method delivers +0.58 and +0.56 BIoU gains on the validation and test sets, respectively. These results highlight that our framework is particularly effective in preserving boundary details and handling complex structures in high-resolution segmentation tasks.
\rerev{However, these boundary gains are accompanied by mIoU decreases from 88.97 to 88.54 on the validation set and from 88.21 to 88.09 on the test set. This boundary-region accuracy trade-off is a limitation of the current framework: improved boundary delineation does not necessarily translate into higher overall mIoU.} 
\rev{Regarding the slight decrease in mIoU under the MaSSFormer-ResNet50 setting, we attribute it to occasional internal fragmentation in texture-rich regions, where intra-class patterns may be over-emphasized as boundary-like structures. To substantiate this explanation, the supplementary material provides further analyses based on boundary-sensitive and interior-consistency metrics, small-fragment statistics, and an Oracle-FR diagnostic. In addition to these quantitative analyses, representative failure-case visualizations further illustrate such fragmentation in texture-rich regions.}

\begin{table}[t]
  \centering
  \footnotesize 
  \caption{Quantitative Evaluation on Selected Categories of MaSS-val. Note that the category `others' includes a set of accurately segmented objects without explicitly defined class names.}
  \label{tab:mattingclass}
  \setlength{\tabcolsep}{5pt}
  \begin{tabular}{l|cc|cc|cc}
\toprule 
\multirow{2}{*}{Method} &
\multicolumn{2}{c|}{Human}  &
\multicolumn{2}{c|}{Vegetation} & 
\multicolumn{2}{c}{Others}  \\
 & mIoU & BIoU &  mIoU & BIoU &  mIoU & BIoU \\
\midrule  
MaSSFormer-Lite & \textbf{96.98} & 61.01 &  88.90 & 49.31 & 67.62 & 26.02\\ 
+ Ours & 96.79 & \textbf{62.00} & \textbf{89.59} & \textbf{50.31} & \textbf{67.85} & \textbf{27.51} \\ 
\midrule 
MaSSFormer & 97.44 & 64.62 & 89.76 & 50.36  & \textbf{71.27} & 30.84 \\ 
+ Ours & \textbf{98.11} & \textbf{66.06} & \textbf{90.49} & \textbf{52.09} & 70.24 & \textbf{31.19} \\

\bottomrule
\end{tabular}
\end{table}

Meanwhile, Table \ref{tab:mattingclass} reports detailed quantitative results on several representative and challenging categories from the MaSS-val dataset, including `human', `vegetation', and `others', which are characterized by complex shapes and dense boundary structures, making them particularly sensitive to segmentation precision.
Our method consistently improves BIoU~\cite{cheng2021boundary} across all representative categories. Specifically, compared with the MaSSFormer-Lite baseline, our approach achieves BIoU gains of 1.49, 0.99, and 1.00 on `others', `human', and `vegetation', respectively. Similarly, when integrated with the full MaSSFormer, our method yields increases of 0.35, 1.44, and 1.73 on these categories. These consistent gains indicate that our framework effectively enhances boundary fidelity and fine-grained structure representation, demonstrating its capability in handling high-resolution, detail-rich categories.

\textbf{Qualitative Results.}
Fig.~\ref{fig:seg_result_mass} shows some results on the high-resolution, matting-level MaSS13K dataset, where our method achieves more complete segmentation, especially for fine-grained and detail-rich regions.
As observed on the first column, our method successfully captures the intricate and scattered hair strands, whereas the baseline produces noticeable blurring and fails to distinguish the fine structures from background. Similarly, in the last column, our approach more accurately delineates the extremely thin foliage and branches. By effectively modeling these thin structures, our method maintains structurally coherent and well-defined boundaries that closely match the ground truth, while the baseline tends to generate fragmented or overly smoothed results.

\subsection{Instance Segmentation and Panoptic Segmentation }
To further validate the universality of our method, we extend the evaluation to instance segmentation and panoptic segmentation tasks. We conduct experiments on the Cityscapes~\cite{cordts2016cityscapes} dataset using Mask2Former with a ResNet-50 backbone as the segmentation framework. 
\rerev{As detailed in Table~\ref{tab:ins-city}, compared with state-of-the-art approaches such as SAPA-B~\cite{lu2022sapa}, Dysample+~\cite{liu2023learning}, and FreqFusion~\cite{chen2024frequency}, our method achieves competitive results across both tasks. 
Specifically, in instance segmentation, our approach achieves 38.5 instance AP, tying with DySample+ and FreqFusion, while obtaining the highest AP50 of 64.9 among the compared methods.}
Similarly, for panoptic segmentation, we achieve superior performance with a PQ of 63.3, $\text{AP}^{\text{Th}}_{\text{pan}}$ of 38.7, and $\text{mIoU}_{\text{pan}}$ of 79.7. These results further validate the universality of our framework, confirming its ability to consistently boost performance across a broad spectrum of segmentation tasks.

\begin{table}[t]
  \centering
  \caption{Instance segmentation and panoptic segmentation comparison results on Cityscapes~\cite{cordts2016cityscapes}.}
  \label{tab:ins-city}
  \setlength{\tabcolsep}{8pt}
  \begin{tabular}{l|cc|ccc}
\toprule \multirow{2}{*}{Method} & 
\multicolumn{2}{c|}{Instance} &
\multicolumn{3}{c}{Panoptic} \\
& AP & AP50 & PQ & {$\text{AP}^{\text{Th}}_{\text{pan}}$} & {$\text{mIoU}_{\text{pan}}$} \\
\midrule  
Bilinear & 37.4  & 61.9  & 62.1 & 37.3 & 77.5 \\ 
+ SAPA-B~\cite{lu2022sapa} & 37.9  &  64.3 & 62.2 & 37.5 & 79.0\\ 
+ Dysample+~\cite{liu2023learning} & \textbf{38.5}  & 63.7  & 62.5 & 38.3 & 78.7\\ 
+ FreqFusion~\cite{chen2024frequency} & \textbf{38.5}  & 62.9  & 62.9 & 38.4 & 79.0\\ \midrule 
\rowcolor{gray!20}
+ Ours & \textbf{38.5}  & \textbf{64.9}  & \textbf{63.3} & \textbf{38.7} & \textbf{79.7}  \\ 
\bottomrule
\end{tabular}
\end{table}

\subsection{Ablation Study}



\begin{table}[t]
  \centering
  \caption{Ablation study on different components.}
  \label{tab:Ablation}
  \setlength{\tabcolsep}{6pt}
  \begin{tabular}{c|c|cc|ccc}
\toprule {2DGS} & {CLAGS} & {Resampling}  &  RBE & {mIoU}  & \rev{BIoU} & \rev{BF-score} \\ \midrule 
\ding{53} & \ding{53} & \ding{53} & \ding{53} &  41.1 & 30.3 & 44.5\\  \midrule
\checkmark & \ding{53} & \ding{53} & \ding{53} & {41.6} &{30.8} & {44.7}\\ 
\checkmark &\checkmark & \ding{53} &  \ding{53} & 42.5 & 31.7 & 45.7\\
\checkmark & \ding{53} & \checkmark & \ding{53} & 41.9 & 31.6 & 45.6\\
\checkmark & \ding{53} & \checkmark & \checkmark &  42.2 & 31.7 & 45.9\\
 \ding{53} & \checkmark & \checkmark & \checkmark &  43.1 & 32.3 & 46.8\\
 \checkmark & \checkmark & \checkmark & \checkmark &  {\textbf{43.9}} &  {\textbf{33.8}}& {\textbf{48.0}} \\
\bottomrule
\end{tabular}
\end{table}

In this section, we conduct an ablation study to evaluate the effectiveness of our proposed method. We adopt the architecture SegNeXt-T~\cite{guo2022segnext} as the baseline due to its strong performance and computational efficiency. All results are reported on the challenging benchmark ADE20K~\cite{zhou2017scene}.

\subsubsection{Effectiveness of the proposed modules}
Table \ref{tab:Ablation} presents a comprehensive ablation study, systematically evaluating the individual contributions of key components within our framework: the basic 2DGS module equipped with our proposed initialization strategy (denoted as 2DGS), the SSM-based Cross-Layer Alternating Global Scanning module (denoted as CLAGS), the offset-based resampling operator (denoted as Resampling), and its extension with resolution bias estimation module (denoted as RBE).

\rev{When 2DGS is introduced independently, it yields modest gains of 0.5 mIoU, 0.5 BIoU, and 0.2 BF-score (see the second row in Table \ref{tab:Ablation}), which nonetheless validates the potential of utilizing Gaussian Splatting for feature representation. This result is consistent with the limitations discussed in Sec.~III-B, indicating that fully realizing the potential of 2DGS requires complementary designs around the basic 2DGS module to support reliable Gaussian primitive generation and post-rendering feature refinement.}

As observed in the third row, combining CLAGS with 2DGS results in a notable performance boost (i.e., 1.4 mIoU), demonstrating a clear synergy between the two. This confirms that CLAGS effectively empowers the model to reconstruct continuous Gaussian fields from discrete features.
In parallel, integrating the resampling operator with 2DGS leads to a notable improvement of 0.8 mIoU (see the fourth row), highlighting its effectiveness in enhancing feature representation within the frequency domain. When further augmented with the RBE mechanism, which explicitly directs offset estimation toward resolution-sensitive regions, the performance gain expands to 1.1 mIoU (see the fifth row). This result validates the high-frequency enhancement capability of the Resampling operator, particularly when optimized by the spatial selectivity of RBE.

\rerev{To further assess the contribution of the 2DGS-based representation within GSSeg, we replace it with a simple bilinear interpolation scheme.}
\rerev{Compared with the variant without 2DGS in the second-to-last row, which retains CLAGS and RBE-guided resampling, the full model further improves mIoU from 43.1 to 43.9, BIoU from 32.3 to 33.8, and BF-score from 46.8 to 48.0. The gains of 1.5 points in BIoU and 1.2 points in BF-score are particularly notable, highlighting the additional benefits of the 2DGS representation for boundary delineation and fine-structure preservation. 
Moreover, these gains are larger than those achieved by standalone 2DGS in Rows 1-2, supporting the complementary roles of CLAGS, 2DGS, and RBE-guided resampling within the integrated framework. 
This joint design integrates CLAGS to support adaptive Gaussian kernel generation, 2DGS-based intermediate feature representation, and RBE-guided resampling to compensate for high-frequency attenuation. Consequently, the full model achieves the best overall performance, with a total improvement of 2.8 mIoU over the original SegNeXt-T baseline.
A controlled comparison with learned alternatives, with CLAGS and RBE-guided resampling retained, is provided in the supplementary material and further supports the complementary boundary benefits of 2DGS.
}

\rev{Having established the effectiveness of the full design, we further examine the computational cost of each component in Table~\ref{tab:module_efficiency}. The results show that CLAGS contributes the largest share of the additional parameters and FLOPs, while 2DGS rendering and spatial resampling dominate the runtime overhead. By contrast, RBE adds only 0.06M parameters, 0.04G FLOPs, and 0.36\,ms latency.}


\begin{table}[t]
\centering
\caption{\rev{Module-level computational overhead of GSSeg.}}
\label{tab:module_efficiency}
\setlength{\tabcolsep}{11pt}
\begin{tabular}{l|c|c|c}
\toprule
\rev{Module} & \rev{Params (M)} & \rev{FLOPs (G)} & \rev{Latency (ms)} \\
\midrule
2DGS
& 0.16 & 0.10 & 3.03 \\

CLAGS
& {0.67} & {0.82} & 2.57 \\

Resampling
& 0.11 & 0.09 & 3.04 \\

RBE
& 0.06 & 0.04 & 0.36 \\
\midrule
Overall
& 1.06 & 1.02 & 9.76 \\
\bottomrule
\end{tabular}
\end{table}

\begin{table}[t]
\centering
\caption{Comparison of CLAGS and generic Mamba-based visual modeling strategies on ADE20K~\cite{zhou2017scene}.}
\label{tab:Ablation_com}
\setlength{\tabcolsep}{4.5pt}
\begin{tabular}{l|c|c|c|c|c}
\toprule
Method & Params (M) & FLOPs (G) & mIoU & \rev{BIoU} & \rev{BF-score} \\
\midrule
Baseline
& 4.58 & 6.82 & 42.2 & 31.7 & 45.9 \\

Cross-Attention
& 5.27 & 9.22 & 43.7 & 33.4 & 47.2 \\

\rev{VMamba~\cite{liu2024vmamba}}
& 5.32 & 7.61 & 43.2 & 32.8 & 46.9 \\

\rev{PlainMamba~\cite{yang2024plainmamba}}
& 5.32 & 7.61 & 42.9 & 32.6 & 46.7 \\

\rowcolor{gray!20}
CLAGS (Ours)
& 5.32 & 7.61 & \textbf{43.9} & \textbf{33.8} & \textbf{48.0} \\
\bottomrule
\end{tabular}
\end{table}

\subsubsection{Analysis on CLAGS}
\rev{As shown in Table~\ref{tab:Ablation_com}, to further assess the contribution of CLAGS, we compare it with four alternative variants under the same 2DGS framework: (1) a baseline without cross-layer interaction; (2) a standard Cross-Attention mechanism (using $\mathbf{X}^{l+1}$ as the query and $\mathbf{X}^{l}$ as the key and value); (3) a VMamba-based~\cite{liu2024vmamba} variant with raster scanning; and (4) a PlainMamba-based~\cite{yang2024plainmamba} variant with snake scanning. For a fair comparison, the VMamba- and PlainMamba-based variants replace only the scanning strategy of CLAGS.}

\rev{Cross-Attention effectively captures global dependencies and improves mIoU from 42.2 to 43.7. However, its dense interactions may dilute fine-grained cues from spatially corresponding local neighborhoods while introducing higher computational cost. In contrast, our CLAGS leverages causal sequence modeling to enforce explicit spatial correspondence constraints, thereby concentrating attention primarily on the corresponding neighborhood for more precise localization of fine-grained information. Consequently, our method not only achieves superior segmentation performance (+0.2 mIoU) but also requires 17\% fewer GFLOPs, highlighting its efficiency and effectiveness.
CLAGS also consistently outperforms the generic Mamba-style variants. Compared with VMamba and PlainMamba, it improves mIoU by 0.7 and 1.0 points, BIoU by 1.0 and 1.2 points, and BF-score by 1.1 and 1.3 points, respectively, under identical computational complexity. These results demonstrate that the advantage of CLAGS arises from its cross-layer alternating token organization, rather than merely from introducing an SSM operator. }


\begin{table}[t]
  \centering
  \caption{Ablation study on RBE.}
  \label{tab:Ablation4}
  \setlength{\tabcolsep}{12pt}
  \begin{tabular}{c|cc|c}
\toprule Method & \makecell[c]{Average Pooling\\Descriptor} & \makecell[c]{Max Pooling\\Descriptor}  & mIoU \\ \midrule 
w/o RBE & \ding{53} & \ding{53} & 43.2\\ \midrule 
\multirow{3}{*}{w/ RBE} & \checkmark & \ding{53} & 43.5 \\
 & \ding{53} & \checkmark & 43.2 \\
& \checkmark & \checkmark & \textbf{43.9} \\
\bottomrule
\end{tabular}
\end{table}

\begin{table}[t]
  \centering
  \caption{Ablation study on the Gaussian Kernel Initialization. }
  \label{tab:Ablation5}
 \setlength{\tabcolsep}{7pt}
  \begin{tabular}{c|c|ccc|c}
\toprule \multirow{2}{*}{Method} & Range Init & \multicolumn{3}{c|}{Constant Init} & \multirow{2}{*}{mIoU}\\ 
 & [0.4,2.0] & 0.4 & 2.0 & Ours & \\ \midrule 
w/o 2DGS & \ding{53} & \ding{53} & \ding{53} & \ding{53} & 41.1 \\
\midrule
\multirow{4}{*}{w/ 2DGS} & \checkmark &  & &  & 41.0 (-0.1)  \\
& & \checkmark & & & 41.4 (+0.3) \\
& & & \checkmark & &  41.4 (+0.3) \\
 & & & & \checkmark & \textbf{41.6 (+0.5)}  \\ 
\bottomrule
\end{tabular}
\end{table}

\begin{figure}[t]
    \centering
\includegraphics[width=1.0\linewidth]{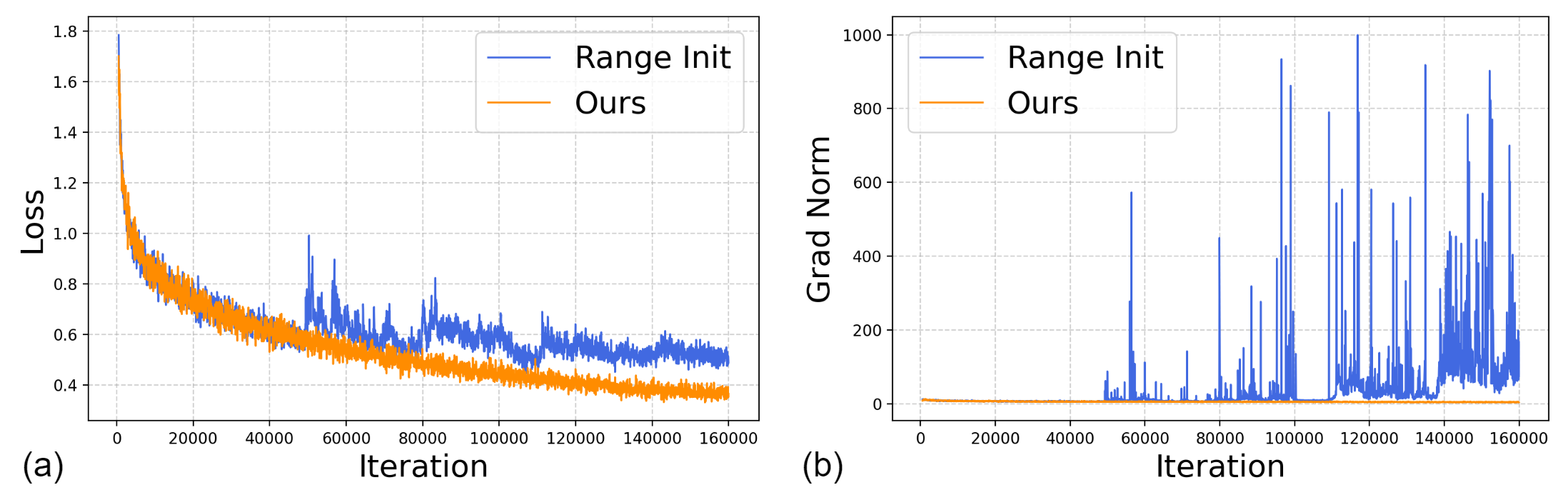}
    \caption{Training stability comparison between the traditional range-based initialization (Range Init) and our proposed Gaussian initialization strategy. (a) Training loss curves. (b) L2 norm of gradients during training.}
    \label{fig:init_curve}
\end{figure}


\begin{table}[t]
  \centering
  \caption{Ablation study on the Gaussian kernel bank across multiple datasets.}
  \label{tab:Ablation3}
  \setlength{\tabcolsep}{15pt}
  \begin{tabular}{c|c|c|c|c}
\toprule Number & 50 &  100 & 200 & 400 \\ \midrule 
ADE20K & 43.7 & \textbf{43.9} & 43.3 & 43.3\\
\rev{COCO-Stuff} & 40.7 & \textbf{40.9} & 40.6 & 40.7\\
\rev{Cityscapes} & 81.1 & \textbf{81.2} & 80.5 & 80.4\\
\bottomrule
\end{tabular}
\end{table}

\begin{figure}[t]
    \centering
    \includegraphics[width=0.95\linewidth]{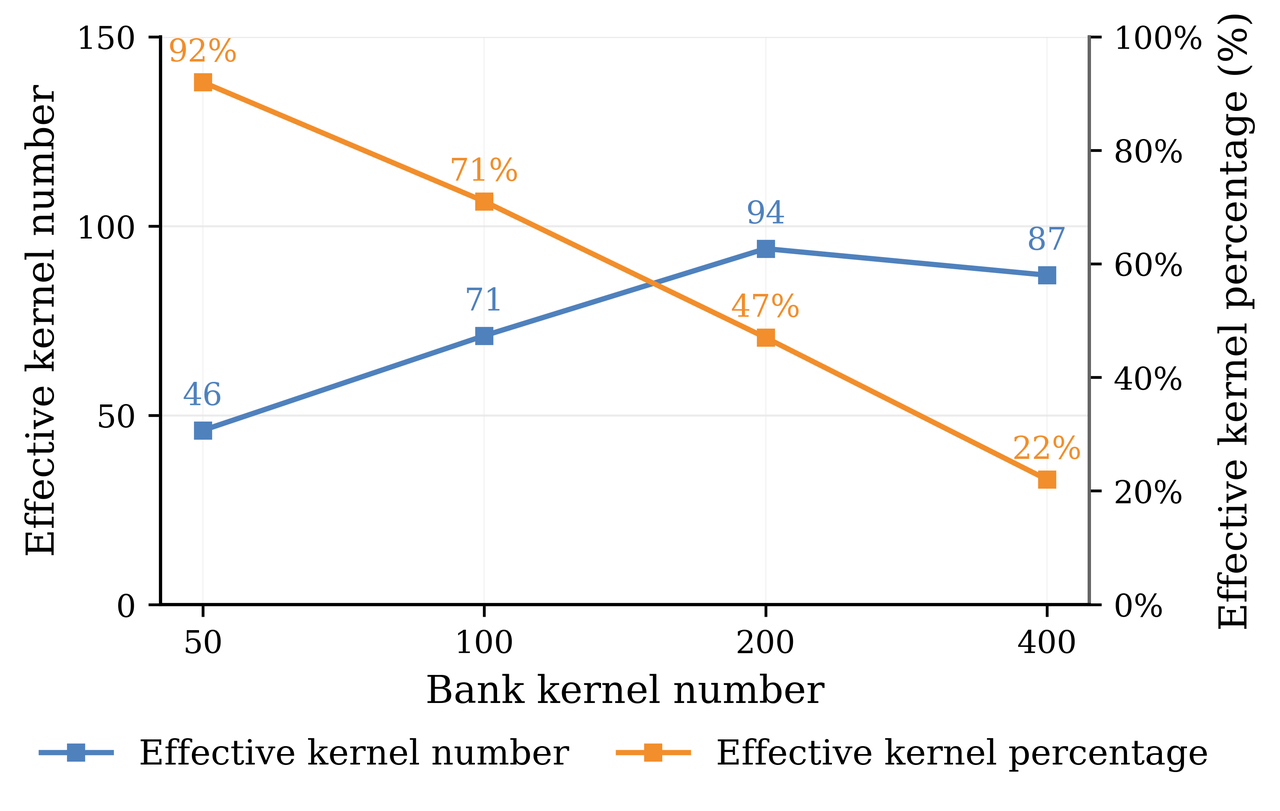}
    \caption{\rev{Utilization analysis under different Gaussian kernel bank sizes. The blue curve denotes the number of effective kernels, while the orange curve shows their percentage relative to the total bank size. 
    }
    }
    \label{fig:kernel_usage1}
\end{figure}

\subsubsection{Analysis on RBE}
As shown in Table \ref{tab:Ablation4}, integrating RBE consistently improves segmentation performance. Using the average pooling descriptor alone yields a moderate gain, serving as a robust reference for high-frequency structures. Conversely, employing only the max pooling descriptor results in marginal improvement; while it captures richer high-frequency details, it is susceptible to noise interference. The optimal performance of 43.9 mIoU is achieved when combining both, validating their complementary roles: average pooling establishes a robust high-frequency reference, while max pooling supplements it with finer and richer detailed information.

\subsubsection{Analysis on Gaussian kernel initialization strategy}
As shown in Table \ref{tab:Ablation5}, the choice of Gaussian kernel initialization has a clear influence on the performance of the 2DGS-based model. The traditional range-based initialization (Range Init)~\cite{hu2025gaussiansr} fails to provide stable optimization and even slightly degrades performance compared with the baseline on the first row. Its reported metric is the mean of five runs, as different kernels are randomly selected at the start of training. The result on the second row indicates that the uniformly spaced initialization introduces instability during the training process, resulting in a decline in performance. In contrast, constant initialization (Constant Init) yields notable improvements. Initializing all kernels to either a small constant (0.4) or a large constant (2.0) consistently leads to performance gains. Most importantly, our proposed initialization strategy achieves the best performance, demonstrating that starting from a homogeneous Gaussian field offers a more stable optimization environment and better aligns with the objective of constructing continuous feature representations.
Moreover, as illustrated in Fig.~\ref{fig:init_curve}, we further visualize the training behavior of the two initialization strategies. Compared with the conventional range-based initialization~\cite{hu2025gaussiansr}, our proposed approach effectively improves training stability. Specifically, in Fig.~\ref{fig:init_curve}(a), our method achieves smoother and faster loss convergence, whereas the range-based initialization exhibits noticeable oscillations and slower decline. Additionally, Fig.~\ref{fig:init_curve}(b) shows that the gradient norms under range-based initialization frequently spike to extremely high values, reflecting gradient explosion and instability in Gaussian field optimization. In contrast, our method maintains relatively small gradient values throughout training, confirming that uniform initialization provides a more stable and well-conditioned optimization environment.
\subsubsection{Impact of Gaussian Kernel Bank Size}
\rev{Furthermore, we investigate the impact of the number of learnable Gaussian kernels in the kernel bank. As shown in Table~\ref{tab:Ablation3}, $M=100$ consistently achieves the best performance on ADE20K, COCO-Stuff, and Cityscapes, demonstrating its effectiveness across datasets with diverse scene distributions. Increasing the bank size to 200 or 400 brings no further improvement and generally degrades performance. A moderate bank is sufficient because GSSeg adaptively combines Gaussian kernels at each location, whereas larger banks mainly introduce redundancy and optimization difficulty.
The kernel-usage analysis in Fig.~\ref{fig:kernel_usage1} further supports this observation. As the bank size increases from 50 to 100, 200, and 400, the number of effective kernels changes from 46 to 71, 94, and 87, while the corresponding utilization ratio decreases from 92\% to 71\%, 47\%, and 22\%, respectively. The limited growth in the number of effective kernels, together with the substantial decline in utilization, indicates that larger banks mainly introduce redundant or rarely activated candidates and stronger assignment competition rather than proportionally richer geometric coverage. 
}
\rerev{The additional capacity remains underutilized and does not translate into consistent performance gains, highlighting a scalability limitation of the current design. We therefore adopt $M=100$ as an empirical choice that balances geometric diversity and optimization stability across the evaluated settings.}

\begin{figure}[t]
    \centering
    \includegraphics[width=1.0\linewidth]{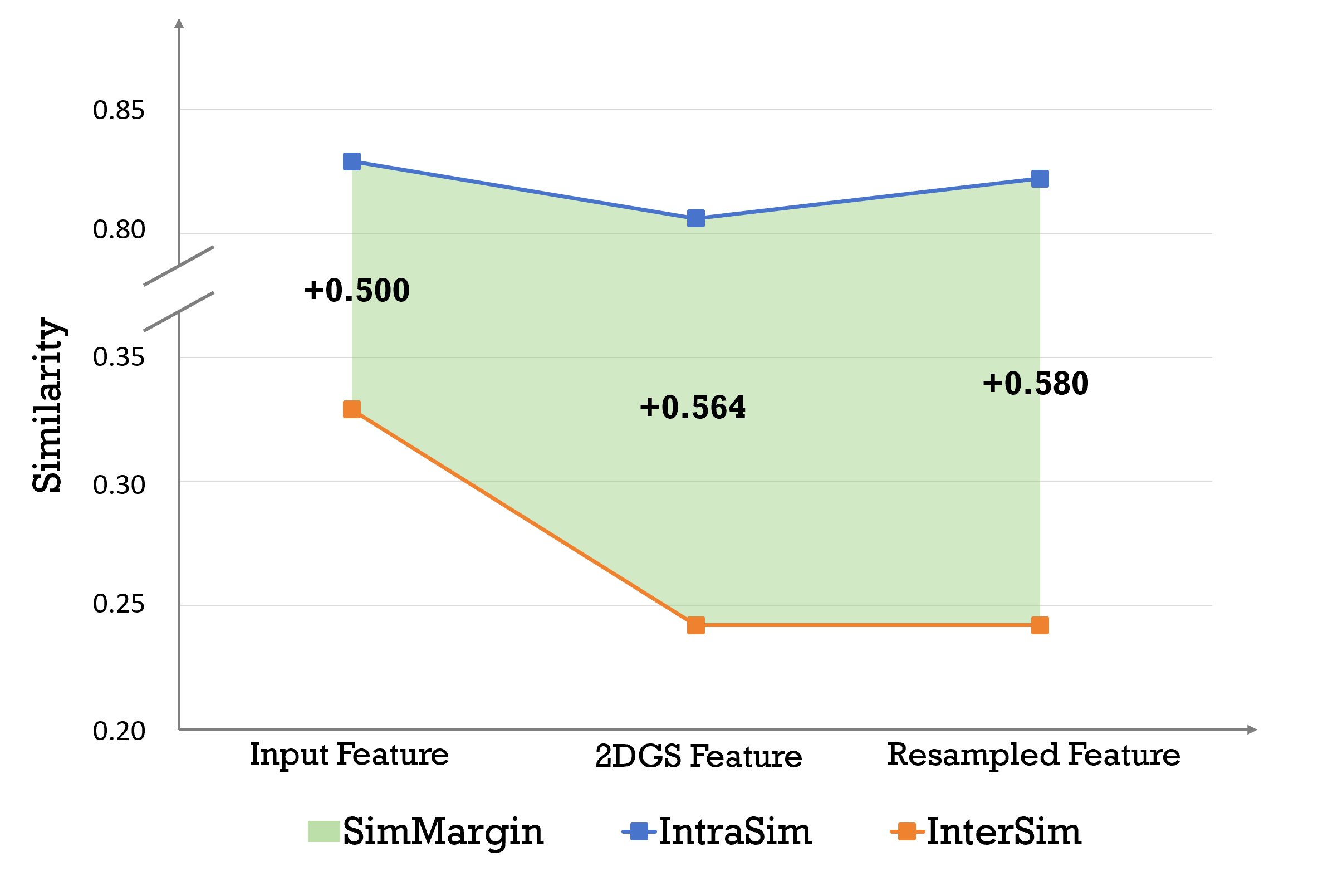}
    \caption{Feature Similarity Analysis. We show the changes of intra-category similarity (IntraSim), inter-category similarity (InterSim), and the similarity margin (SimMargin) across different stages of our model. The input feature maps are resized via bilinear interpolation to ensure a consistent spatial resolution with the other features.}
    \label{fig:similarity}
\end{figure}

\subsection{Feature Similarity Analysis} 
According to findings in \cite{zhu2025rethinking}, the efficacy of query-based transformers (e.g., Mask2Former~\cite{cheng2022masked}) fundamentally relies on the quality of the feature space: feature embeddings within the same category should exhibit high similarity (intra-class compactness), while those from different categories must be distinct (inter-class separability). This distinction is particularly critical at object boundaries, where feature mixing directly leads to ambiguous classification. Consequently, the precision of boundary representation is directly reflected by the separability of the underlying features. Motivated by this, we seek to quantitatively verify that our continuous Gaussian representations facilitate highly accurate boundary representation by analyzing feature separability.
Following \cite{chen2024frequency}, we quantify semantic separability using the Similarity Margin. This metric is defined as the difference between intra- and inter-category cosine similarities, calculated relative to the class-wise mean feature vectors (category centers). A larger margin indicates stronger feature discriminability.
As illustrated in Fig.~\ref{fig:similarity}, we conduct feature similarity analysis across the Input, 2DGS, and Resampled stages. The Similarity Margin exhibits a consistent upward trend, growing progressively from 0.500 to 0.564, and finally reaching 0.580. This steady increase quantitatively indicates that our method effectively enhances feature discriminability, facilitating robust semantic separability in feature representations at boundaries, thereby contributing to improved segmentation accuracy.

\section{Conclusion}
\label{sec:conclusion}
\rev{We tackle the challenge of accurate semantic segmentation in regions with complex contours, where the direct manipulation of discrete feature representations often results in boundary misalignment and jagged contours. To address this, we propose GSSeg, a novel framework that transforms discrete features into continuous intermediate Gaussian fields to enable complex structure modeling.}
To mitigate incomplete granularity information in low-resolution features, we introduce a cross-layer neighborhood interaction scheme utilizing alternating global scanning via SSMs for adaptive Gaussian kernel generation. Furthermore, to overcome the inherent low-pass limitations of Gaussian rendering, we introduce spatial uncertainty-aware resampling driven by resolution bias estimation, which explicitly localizes high-frequency regions to effectively recover high-frequency components. Additionally, we design an effective Gaussian kernel initialization strategy that approximates Gaussian radial basis function interpolation, establishing a well-conditioned prior to ensure training stability. 
\rev{Experiments on multiple benchmarks and across diverse segmentation architectures demonstrate the consistent effectiveness of GSSeg, particularly in precise boundary representation. }
\rerev{However, the current fixed-size Gaussian kernel bank exhibits limited scalability, as additional capacity does not consistently translate into performance gains. Future work will explore dynamically adjusting the kernel bank size to improve capacity utilization and scalability. We will also explore extending GSSeg to other dense prediction tasks, such as monocular depth estimation and optical flow estimation, where its boundary-preserving representation may offer similar benefits.}


\bibliographystyle{IEEEtran}
\bibliography{references}

\newpage

\begin{IEEEbiography}
[{\includegraphics[width=1in,height=1.25in,clip,keepaspectratio]
{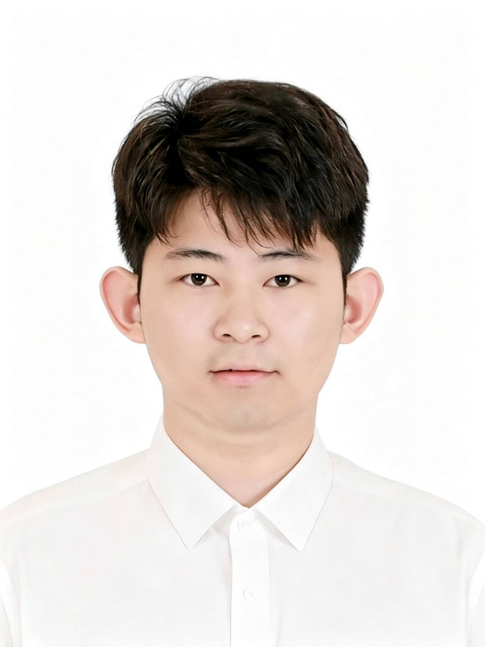}}]
{Gaocheng Zhang}
is currently working toward the master’s degree with the College of Computer and Data Science, Fuzhou University, China. His research interest lies primarily in computer vision.
\end{IEEEbiography}

\begin{IEEEbiography}
[{\includegraphics[width=1in,height=1.25in,clip,keepaspectratio]
{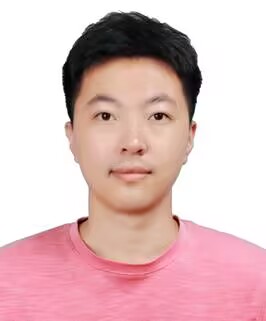}}]
{Qi Li}
is currently a doctoral student from the College of Computer and Data Science, Fuzhou University, China. He received the B.E. degree from Fuzhou University. His research interest lies primarily in computer vision.
\end{IEEEbiography}

\begin{IEEEbiography}
[{\includegraphics[width=1in,height=1.25in,clip,keepaspectratio]
{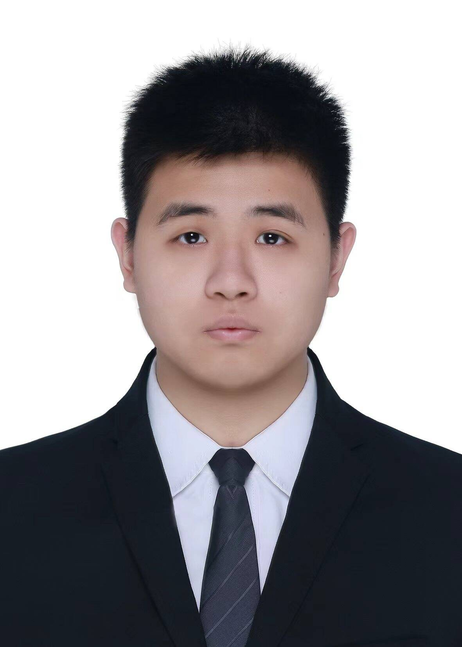}}]
{Longxi Zheng}
is currently pursuing the bachelor’s degree at the College of Computer and Data Science, Fuzhou University, China. His research interests focus on computer vision.
\end{IEEEbiography}

\begin{IEEEbiography}
[{\includegraphics[width=1in,height=1.25in,clip,keepaspectratio]
{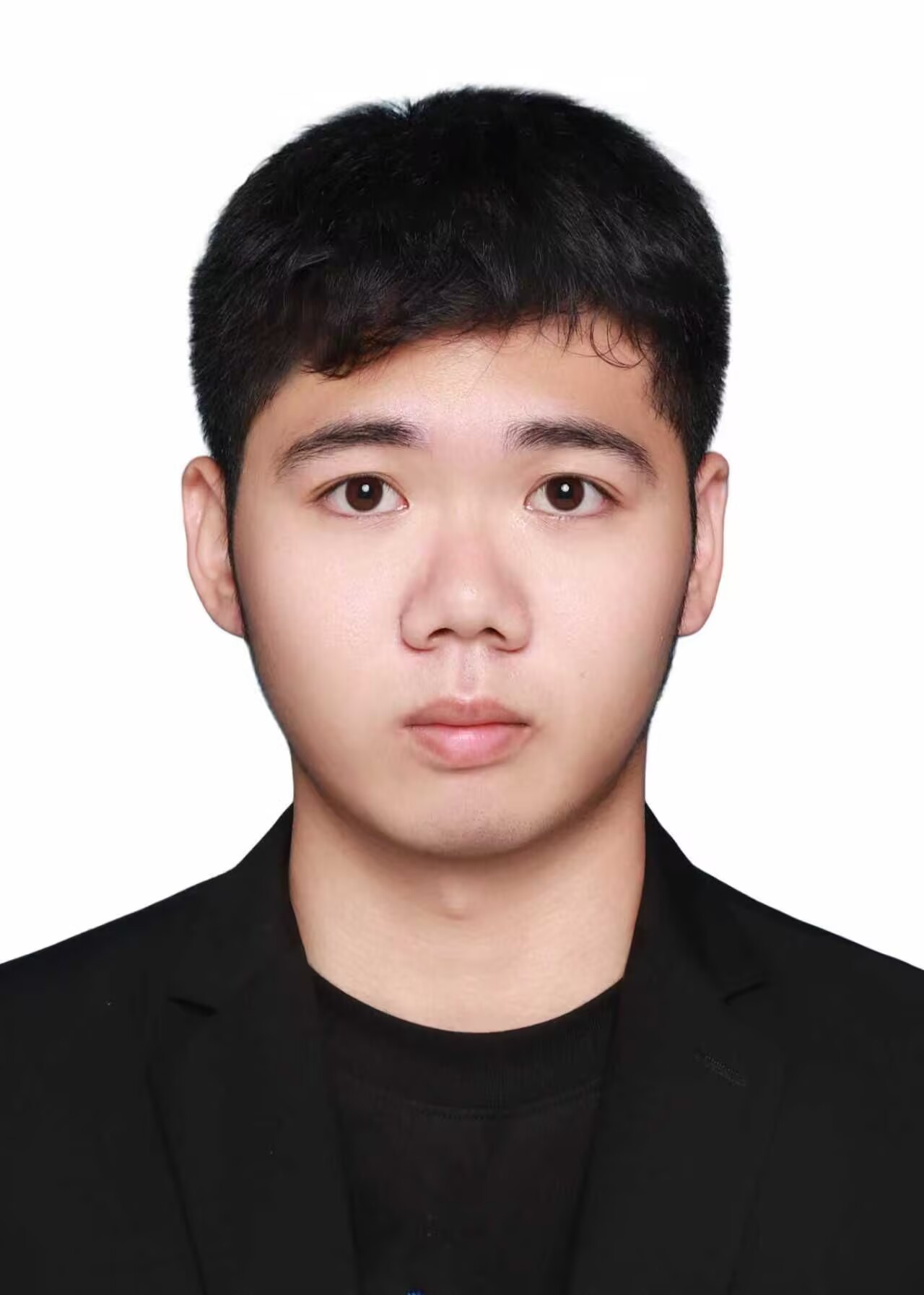}}]
{Junjie Huang}
is currently working toward the master’s degree with the College of Computer and Data Science, Fuzhou University, China. His research interest lies primarily in computer vision.
\end{IEEEbiography}

\begin{IEEEbiography}
[{\includegraphics[width=1in,height=1.25in,clip,keepaspectratio]
{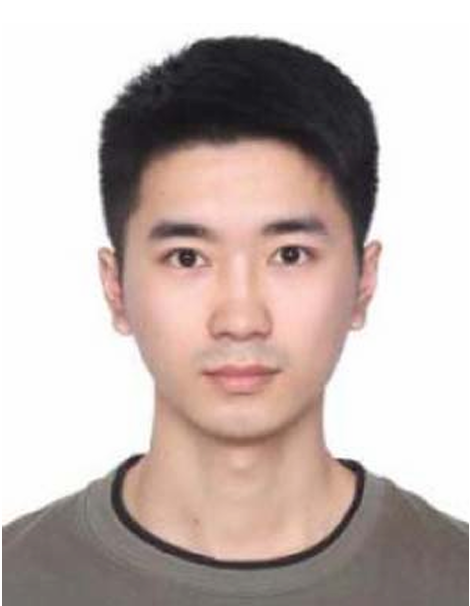}}]
{Jiaxin Cai}
received the BE degree from Fuzhou University. He is currently working toward the doctoral degree with the College of Computer and Data Science, Fuzhou University, China. His research interest lies primarily in computer vision.
\end{IEEEbiography}

\begin{IEEEbiography}
[{\includegraphics[width=1in,height=1.25in,clip,keepaspectratio]
{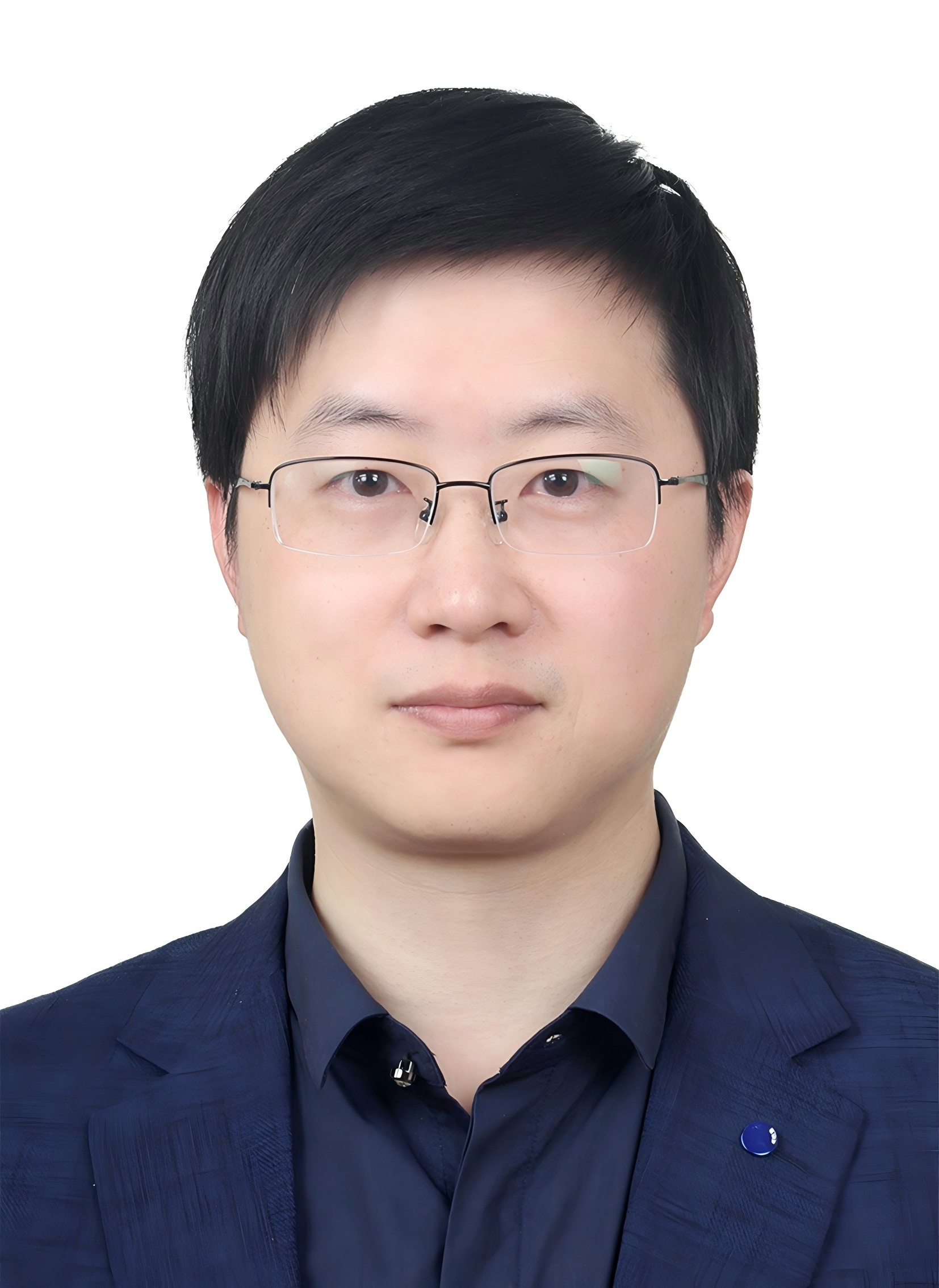}}]
{Xingsi Xue}
received the PH.D. degree from Xidian University, China, in 2014. He was a post-doc fellow at School of Engineering and Computer Science, Victoria University of Wellington, New Zealand, in 2022 and 2023. Currently, he is a Professor at the College of Artificial Intelligence, Yango University, and a Researcher at the School of Computer Science and Mathematics, Fujian University of Technology. His current research interests include Knowledge and Data Engineering, Intelligent Computation and Machine Learning. He has published over 200 research papers in refereed journals and conferences. He is a Senior Member of IEEE and a Distinguished Member of China Computer Federation (CCF).
\end{IEEEbiography}

\begin{IEEEbiography}
[{\includegraphics[width=1in,height=1.25in,clip,keepaspectratio]
{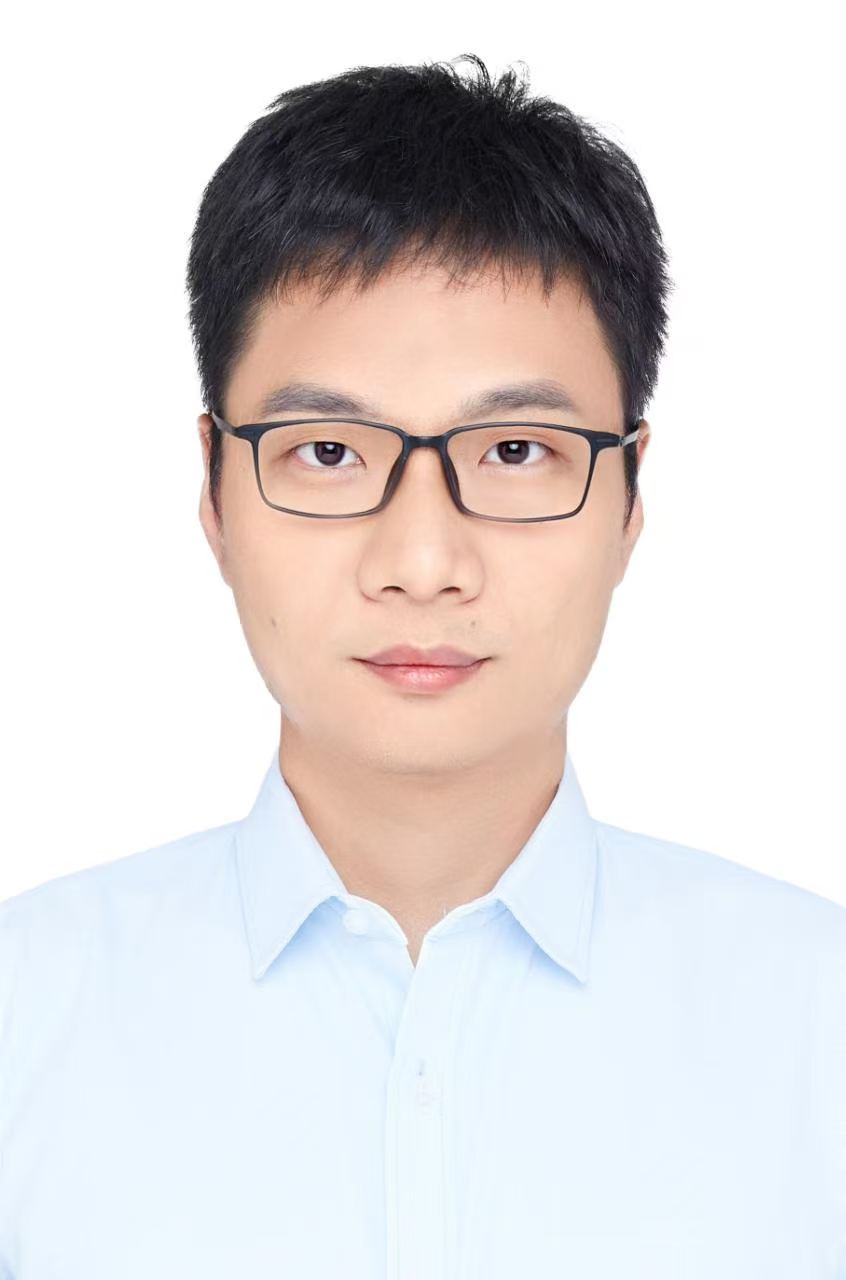}}]
{Wenxi Liu}
is a Professor in the College of Computer and Data Science, Fuzhou University, China. He obtained his Ph.D degree from City University of Hong Kong in 2014. His research interests include crowd analysis, image segmentation, and image processing.
\end{IEEEbiography}

\begin{IEEEbiography}
[{\includegraphics[width=1in,height=1.25in,clip,keepaspectratio]
{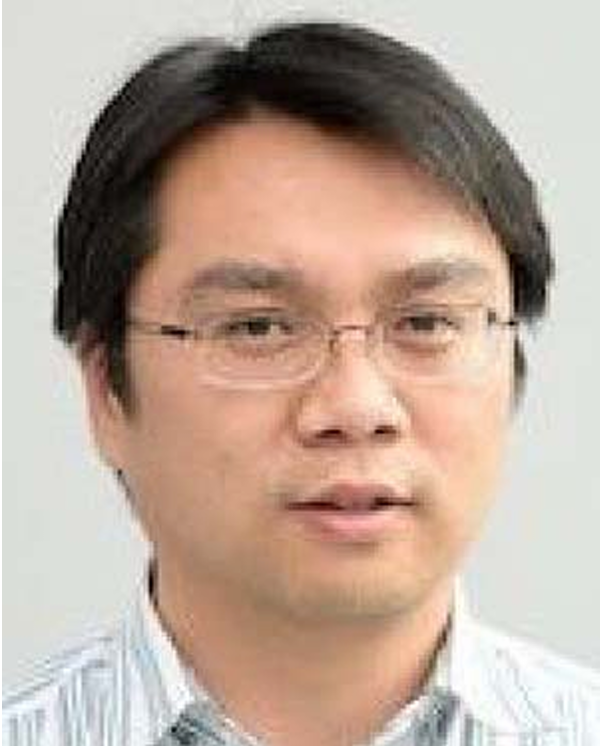}}]
{Chunhua Shen} 
has held the position of chair professor with Zhejiang University, China, since 2022. He has also held a few positions at Australia, including Amazon Australia, University of Adelaide, Monash University, National ICT Australia, and the Australian National University. His research interests include computer vision, foundation models, and embodied AI.
\end{IEEEbiography}

\end{document}